\documentclass{article} 
\usepackage[OT1]{fontenc} 
\usepackage{uav_preprint,times}
\usepackage{amsmath}

\usepackage{amsmath,amsfonts,bm}

\def\eqref#1{equation~\ref{#1}}

\def\1{\bm{1}}

\DeclareMathAlphabet{\mathsfit}{\encodingdefault}{\sfdefault}{m}{sl}
\SetMathAlphabet{\mathsfit}{bold}{\encodingdefault}{\sfdefault}{bx}{n}

\usepackage[hidelinks,hypertexnames=false]{hyperref}
\usepackage{xurl}
\usepackage{graphicx}
\usepackage{wrapfig}
\usepackage{algorithm}
\usepackage{algpseudocode}
\usepackage{booktabs}
\usepackage{float}
\usepackage{longtable}
\usepackage{needspace}
\usepackage{xcolor}

\algrenewcommand{\algorithmicrequire}{\textbf{Input:}}
\algrenewcommand{\algorithmicensure}{\textbf{Output:}}

\title{What Should We Generate for UAV Detection?}

\author{Mengzhe Shi\textsuperscript{1},\enspace Yuran Wang\textsuperscript{2},\enspace
        Wenxuan Liu\textsuperscript{2},\enspace Zhaofei Yu\textsuperscript{2}}
\affiliation{\textsuperscript{1}\,Beijing University of Posts and Telecommunications\\
             \textsuperscript{2}\,Peking University}
\hypersetup{
    pdftitle={What Should We Generate for UAV Detection?},
    pdfauthor={Mengzhe Shi, Yuran Wang, Wenxuan Liu, Zhaofei Yu}
}

\begin{document}

\maketitle

\begin{abstract}
Generative augmentation expands the environmental coverage for
small unmanned aerial vehicle (UAV) detection, but semantically
distinct conditions can produce similar changes in detector features.
We propose a detector-guided framework for selecting which adverse conditions to combine for training.
A two-stage decoupled generation pipeline separates background editing from source-UAV integration, enabling annotation reuse and providing a shared target reference across conditions.
A frozen detector trained on clean images measures paired changes in context features.
Their similarities guide backward greedy selection through a
coverage--redundancy objective.
Experiments with five candidate conditions and two detector
architectures show that selected two- to four-condition sets
achieve higher external mean AP than on clean images and all condition sets,
while exceeding the expected AP of uniform random selection at the same subset size.
For selected three-condition sets, paired comparisons over
13 training seeds show significant gains over Full generation
of 1.29 AP points for RT-DETRv2-S and 0.74 points for YOLO11m.
The RT-DETRv2-S gain also remains significant against Full generation with a matched clean/generated sampling ratio.
\end{abstract}

\section{Introduction}
\label{sec:introduction}

\begin{figure}[htbp]
    \centering
    \includegraphics[width=0.92\linewidth]{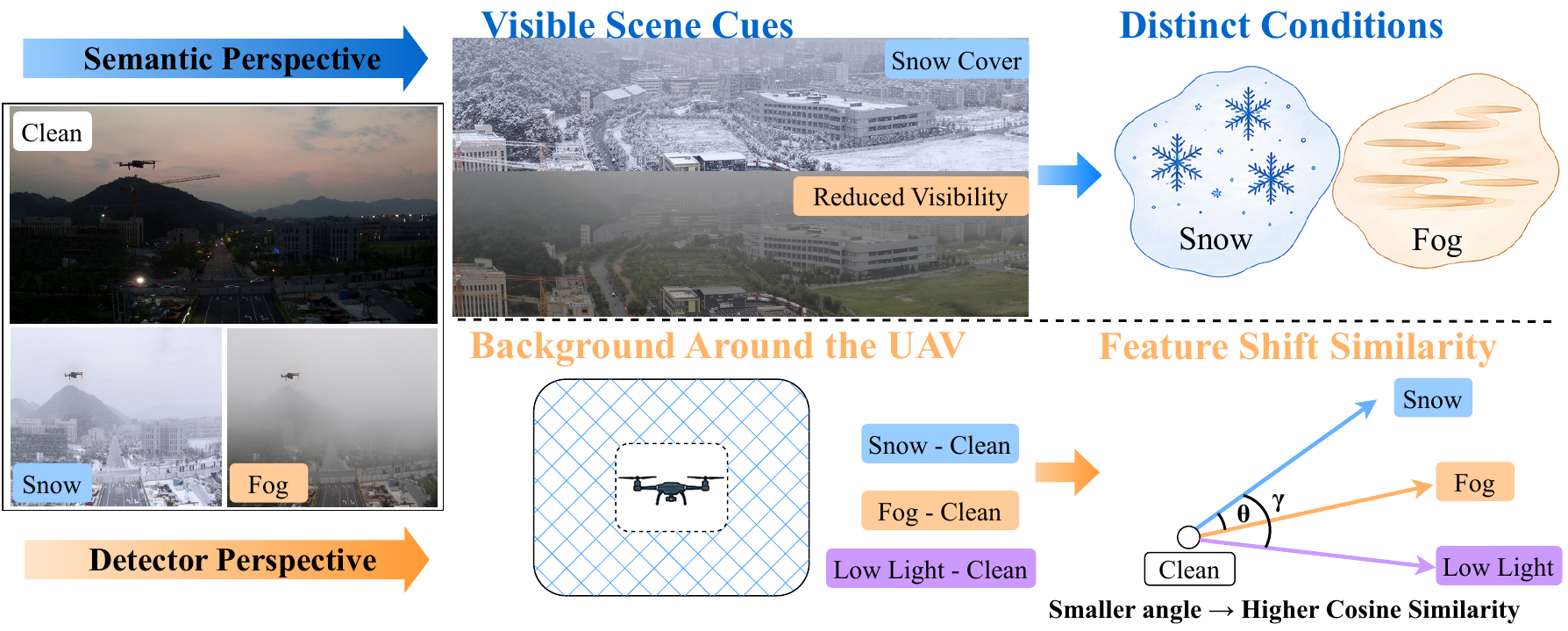}
   \caption{\textbf{Semantic perspective versus detector perspective.}
Snow covers the ground, while fog reduces visibility (top).
The lower-right schematic shows how snow (blue) and fog (orange) can
shift context features around the UAV relative to those of the same
clean image. A smaller angle $\theta$ between the arrows indicates
higher cosine similarity between the two feature shifts.}
    \label{fig:motivation}
\end{figure}

Generative augmentation can extend detector training beyond the conditions represented in annotated data. Layout-conditioned diffusion models can generate synthetic images for object detection \citep{chen2024geodiffusion}, while adverse-condition synthesis expands environmental coverage for visual perception \citep{tremblay2021rainrendering,qian2025weatherdg}. This is particularly valuable for detecting unmanned aerial vehicles (UAVs), as they often occupy only a small portion of the image against a changing background \citep{zheng2021detfly}. Adverse conditions further reduce visibility and impair detection performance \citep{munir2024uavdistortions}. To improve robustness, prior work has combined original images with images synthesized under predefined adverse conditions in fixed proportions for detector training \citep{gurbindo2025weatheraugmentation}. However, it remains unclear which conditions should be combined to improve detection performance. We study which adverse conditions should be generated and combined for UAV detector training.

Since the selected conditions are used for detector training, their differences should also be examined in relation to the detection task. Semantically distinct conditions may affect the detector in similar ways (Figure~\ref{fig:motivation}). This motivates comparing conditions from the detector's perspective when constructing augmentation sets.

For small UAVs, editing the environment directly may also alter or erase the target, undermining the original annotations. Therefore, generative augmentation should change the environment while maintaining a consistent target reference across conditions.

We propose a detector-guided generative augmentation framework for UAV detection that combines two-stage decoupled generation with coverage-redundancy condition selection. The generation strategy separates environmental editing from target integration to provide a shared target reference across different generative conditions. The selection strategy uses paired context responses from a frozen, clean-trained detector to determine which conditions to retain. Images generated under the selected conditions are combined with clean images for detector training.

Our contributions are threefold:
\begin{itemize}
    \item We propose detector-guided condition selection for
    generative augmentation.
    Paired context-feature changes from a frozen detector
    characterize relationships among candidate conditions,
    and a coverage--redundancy objective guides the selection
    of compact condition sets.

    \item We develop a two-stage decoupled generation pipeline that separates
    background editing from source-UAV integration.
    The resulting paired images support annotation reuse and
    detector-response comparisons under a shared target reference.

    \item We show that selected two- to four-condition sets
    achieve higher external mean AP than Clean-only and
    Full generation with RT-DETRv2-S and YOLO11m,
    while exceeding the expected AP of uniform random selection
    at the same condition counts. Appendix~\ref{app:yolo_validation} provides additional YOLO11m results.
\end{itemize}

\section{Related Work}

\subsection{UAV Detection under Adverse Conditions}
\label{sec:related_uav_detection}

\citet{munir2024uavdistortions} evaluate UAV detection under synthetic rain, motion blur, and image noise, and study augmentation with these corrupted images. Beyond Clear Skies introduces SDV-W, with matched drone scenes across weather and seasons, and studies weather diversity by replacing generic synthetic training images with weather-varied images while maintaining a fixed dataset size \citep{lenhard2026beyond}. Our work focuses on which candidate adverse conditions should be retained together for detector training.

\subsection{Generative Augmentation for Detection}
\label{sec:related_generative_augmentation}

GeoDiffusion and ODGEN control the layout of objects in diffusion-generated detection data \citep{chen2024geodiffusion,zhu2024odgen}.
Aerial image synthesis also addresses object-level control and improves annotation consistency through label refinement \citep{li2026uavgen}.
Weather editing methods improve scene fidelity through control in intrinsic space and structure-aware generation \citep{zhu2026intrinsicweather,ning2026realweather}. Our two-stage decoupled generation strategy maintains a common target reference across generated variants, allowing both detector training and paired response measurement to be carried out consistently.

\citet{mishra2022task2sim} introduce Task2Sim, which adapts simulation parameters to downstream tasks to generate synthetic pre-training data, while prior work compares detectors and synthetic training configurations under adverse conditions \citep{teeti2022visionweather}. Detector feedback can guide both generation and sample selection. DetDiffusion conditions generation on object difficulty estimated by a pretrained detector \citep{wang2024detdiffusion}. Neptune-X selects generated maritime images using attribute-level detection difficulty and sample prediction errors \citep{guo2025neptunex}. We select a set of adverse conditions for augmentation, with each condition contributing generated variants of the source images.

\subsection{Condition Relationships for Augmentation}
\label{sec:related_condition_relationships}

Condition relationships can guide augmentation design.
\citet{mintun2021augmentationcorruption} study augmentation–corruption similarity in classification by averaging transformed-minus-original features over sampled images and comparing the resulting transformation representations. \citet{hsiang2024corruption} select representative corruptions using cross-corruption robustness gains after training condition-specific detectors. For condition selection, we estimate condition relationships without fine-tuning for specific conditions, using a frozen detector to measure context response. We compute cosine similarities within each source image before averaging across sources, then use the resulting relationships to select conditions through a coverage-redundancy objective.

\section{Problem Formulation}
\label{sec:problem_formulation}

\textbf{Data and candidate conditions.}
Let $\mathcal{D}_{\mathrm{clean}}=\{(x_i,y_i)\}_{i=1}^{N}$ be a clean training set for UAV detection, where $y_i$ denotes the UAV bounding-box annotations for image $x_i$ in normalized image coordinates.
We consider a finite set of candidate adverse conditions $\mathcal{T}=\{t_1,\ldots,t_m\}$.
Our experiments use rain, snow, fog, dust, and low light, covering common degradations from precipitation, atmospheric obscuration, and reduced illumination.
Additional conditions can be incorporated by generating paired variants for the same sources, extending the response matrix, and applying the same selection procedure.

\textbf{Paired conditional generation.}
Let $G$ denote the conditional editing pipeline and $\mathcal{I}\subseteq\{1,\ldots,N\}$ a shared set of source-image indices.
For each $t\in\mathcal{T}$, the generated image is $\widetilde{x}_i^{\,t}=G(x_i,y_i;t)$, yielding
\begin{equation}
\mathcal{D}_{t}
=\bigl\{(\widetilde{x}_i^{\,t},y_i):i\in\mathcal{I}\bigr\}.
\label{eq:condition_dataset}
\end{equation}
The generation process reintegrates source UAV content at the annotated locations through soft-mask blending. Shared sources establish clean-generated pairs and corresponding variants across conditions.

\textbf{Condition-set design.}
We seek a nonempty subset $\mathcal{A}\subseteq\mathcal{T}$. Clean data are always retained, giving the training pool
\begin{equation}
\mathcal{D}_{\mathrm{aug}}(\mathcal{A})
=\mathcal{D}_{\mathrm{clean}}
\cup\bigcup_{t\in\mathcal{A}}\mathcal{D}_{t}.
\label{eq:augmented_dataset}
\end{equation}
A detector $f_0$, trained on clean images and then frozen, provides the paired response measurements used to select $\mathcal{A}$.
The final detector is $f_{\mathcal{A}}=\operatorname{Train}(\mathcal{D}_{\mathrm{aug}}(\mathcal{A}))$, where $\operatorname{Train}$ denotes the prescribed detector-training procedure.

\section{Method}
\label{sec:method}

\begin{figure}[!t]
    \centering

    \includegraphics[width=0.88\linewidth]{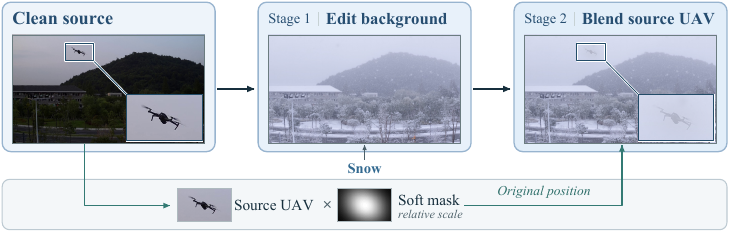}
    \par\smallskip
    {\small (a) Two-stage decoupled generation\par}

    \medskip

    \includegraphics[width=0.88\linewidth]{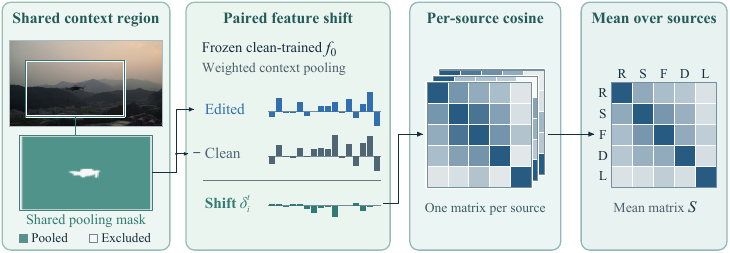}
    \par\smallskip
    {\small (b) Detector-response similarity\par}

    \medskip

    \includegraphics[width=0.88\linewidth]{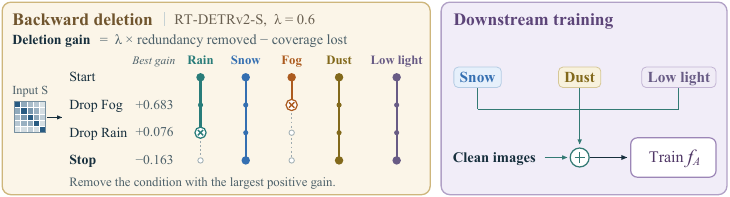}
    \par\smallskip
    {\small (c) Backward greedy condition selection\par}

    \caption{\textbf{Overview of the proposed framework.}
(a) Condition-specific background generation followed by
source-UAV integration through soft-mask blending.
(b) For each source, we compare the frozen detector's context feature
shifts across conditions using cosine similarity. We average the
resulting matrices across sources.
(c) Backward selection balances coverage and redundancy
(here, RT-DETRv2-S at $\lambda=0.6$).}
    \label{fig:framework}
\end{figure}

Figure~\ref{fig:framework} summarizes the three components: two-stage generation, context response measurement with the frozen detector $f_0$, and backward greedy condition selection for training $f_{\mathcal A}$.

\subsection{Two-Stage Decoupled Generation}
\label{sec:decoupled_generation}

We separate condition-dependent background generation from source-UAV integration (Figure~\ref{fig:framework}(a)). For each source image $x_i$, we obtain target masks using Segment Anything \citep{Kirillov_2023_ICCV}, with the normalized boxes $y_i$ converted to image coordinates as prompts. We dilate the binary source-UAV masks to form protection masks, then resize and Gaussian-smooth them to obtain $M_i \in [0,1]^{H\times W}$ on the generation grid. The same $M_i$ is used for input preparation and target integration across all conditions, keeping the blending settings fixed for downstream comparisons.

The first stage generates the background under condition $t$. We prepare the editing input by blending a blurred version of the source image into the target region to help it merge with the surrounding background:
\begin{equation}
x_i^{\mathrm{pre}}
=
M_i\odot\operatorname{Blur}(x_i)
+
(1-M_i)\odot x_i,
\label{eq:target_preprocessing}
\end{equation}
where $\odot$ denotes elementwise multiplication, with mask weights
shared across color channels.
The image editor $G_{\mathrm{bg}}$ receives the full preprocessed image
and a condition-specific background-editing prompt, producing
\begin{equation}
b_i^t=G_{\mathrm{bg}}(x_i^{\mathrm{pre}};t).
\label{eq:background_generation}
\end{equation}
The prompt asks the editor to remove the UAV, introduce no additional
flying objects, and apply condition $t$ while retaining the source
viewpoint and scene layout.

The second stage integrates the source UAV into $b_i^t$ through soft-mask blending:
\begin{equation}
\widetilde{x}_i^{\,t}
=
G(x_i,y_i;t)
=
M_i\odot x_i
+
(1-M_i)\odot b_i^t.
\label{eq:object_integration}
\end{equation}
Source content is blended at its original coordinates without target-specific translation or rescaling, enabling reuse of the source boxes $y_i$.
The shared source content and mask provide a common target reference across conditions for paired response measurement.
Each source--condition pair requires one image-editing call followed by deterministic soft-mask blending.

\subsection{Paired Detector-Response Similarity}
\label{sec:response_similarity}

We characterize each condition through the changes it produces in the
context features of a frozen clean-trained detector $f_0$
(Figure~\ref{fig:framework}(b)).
The same detector is used for all source images and condition variants.
Let $\phi_0(x)\in\mathbb{R}^{C\times H_f\times W_f}$ be a spatial
feature map within a cross-scale fusion module of $f_0$, before
prediction-specific heads; $C$ and $H_f\times W_f$ denote its channel
dimension and grid size.
For RT-DETRv2-S, we use the highest-resolution HybridEncoder output
(stride 8), which combines fine-scale features with information
propagated from coarser levels
\citep{lv2023detrs,lv2024rtdetrv2improvedbaselinebagoffreebies}.
This detection-trained representation remains on a dense grid before
object-query selection, allowing source-defined regional measurements
without matching predicted objects across variants.
Its fine spatial sampling is suited to pooling context around small UAVs.

We pool this feature map within a square centered on the source bounding box, excluding the protection region after additional dilation on the detector-input grid. We map the remaining context region to the feature grid by area averaging, obtaining fractional weights $w_i(p)\in[0,1]$ at locations $p\in\Omega$, where $\Omega$ is the set of feature-grid locations. The same source-derived weights are used for the clean image and all its condition variants. We pool the context features as
\begin{equation}
h_i(x)
=
\frac{\sum_{p\in\Omega} w_i(p)\,\phi_0(x)_p}
{\sum_{p\in\Omega} w_i(p)+\epsilon},
\label{eq:context_pooling}
\end{equation}
where $\epsilon=10^{-12}$ is a numerical stabilizer.

For each clean-generated pair, we subtract the pooled clean features
from the generated features and normalize the resulting difference:
\begin{equation}
\delta_i^t = h_i(\widetilde{x}_i^{\,t}) - h_i(x_i),
\qquad
\widehat{\delta}_i^{\,t}
= \frac{\delta_i^t}{\lVert\delta_i^t\rVert_2+\epsilon}.
\label{eq:paired_context_response}
\end{equation}
Normalizing the difference emphasizes the direction of the context change.

Let $\mathcal I_{\mathrm{meas}}\subseteq\mathcal I$ contain the shared
source indices used for response measurement.
These source images are disjoint from the clean images used to train $f_0$. Both sets are drawn exclusively from the internal training partition (Section~\ref{sec:experimental_setup}).
For each pair of conditions $t,u\in\mathcal T$, we compare their
normalized changes within each source image and average across sources:
\begin{equation}
S_{tu}
=
\frac{1}{|\mathcal I_{\mathrm{meas}}|}
\sum_{i\in\mathcal I_{\mathrm{meas}}}
(\widehat{\delta}_i^{\,t})^{\!\top}\widehat{\delta}_i^{\,u},
\qquad t,u\in\mathcal T.
\label{eq:condition_similarity}
\end{equation}
Larger values indicate more aligned context-response directions.
Averaging these comparisons across the training sources estimates condition relationships for selecting a shared set of augmentation conditions.

\subsection{Coverage-Redundancy Condition Selection}
\label{sec:condition_selection}

We use the response relationships to select conditions that cover the
candidate response patterns while limiting overlap within the selected
set (Figure~\ref{fig:framework}(c)).
We retain the off-diagonal entries from
Equation~(\ref{eq:condition_similarity}) and set $S_{tt}=1$.
For a nonempty $\mathcal A\subseteq\mathcal T$, we use facility-location
coverage \citep{pmlr-v37-wei15} and define pairwise response redundancy as
\begin{equation}
F(\mathcal A)
= \sum_{t\in\mathcal T}\max_{a\in\mathcal A} S_{ta},
\qquad
R(\mathcal A)
= \sum_{\substack{\{a,b\}\subseteq\mathcal A\\a\ne b}} S_{ab}.
\label{eq:coverage_redundancy}
\end{equation}
Coverage represents every original candidate by its most similar retained condition, so removed conditions remain part of the coverage requirement. The pairwise term sums signed response similarities. We combine them as:

\begin{equation}
J_\lambda(\mathcal A)=F(\mathcal A)-\lambda R(\mathcal A),
\qquad \lambda\geq0.
\label{eq:selection_objective}
\end{equation}
Both terms are unnormalized sums. The user-specified $\lambda$ controls
the penalty on response overlap relative to coverage, indirectly
adjusting the size and composition of the retained set.
The training response matrix determines stable $\lambda$ intervals
with unchanged terminal sets.
Among distinct terminal sets of a requested size $K$, our default
selects the one with the highest coverage $F$; ties are resolved by
lower redundancy $R$.
An interior $\lambda$ is taken from an interval yielding that set.

Starting from $\mathcal A=\mathcal T$, we apply backward greedy deletion to remove redundant conditions while accounting for the coverage supplied by the remaining set.
For $|\mathcal A|>1$, the selection-score gain from removing $a\in\mathcal A$ is
\begin{equation}
\begin{aligned}
\Delta_\lambda(a\mid\mathcal A)
&=J_\lambda(\mathcal A\setminus\{a\})-J_\lambda(\mathcal A)\\
&=\lambda\sum_{b\in\mathcal A\setminus\{a\}}S_{ab}
  -\bigl[F(\mathcal A)-F(\mathcal A\setminus\{a\})\bigr].
\end{aligned}
\label{eq:deletion_gain}
\end{equation}
The two terms are the weighted redundancy removed and the coverage lost, respectively.
Each iteration removes the condition with the largest strictly positive
gain, then recomputes all gains on the updated set.
Exact ties follow the fixed order rain, snow, fog, dust, and low light.
Selection stops when no gain is positive or one condition remains.
Algorithm~\ref{alg:condition_selection} summarizes the procedure. For $m=|\mathcal T|$ candidates, each fixed-$\lambda$ run uses $O(m^2)$ candidate-deletion evaluations.

\begin{algorithm}[htbp]
\caption{Backward greedy condition selection}
\label{alg:condition_selection}
\begin{algorithmic}[1]
\Require Candidate set $\mathcal T$, fixed symmetric matrix $S$ with
$S_{tt}=1$, $\lambda\geq0$, and a fixed tie-breaking order
\Ensure Nonempty retained set $\mathcal A\subseteq\mathcal T$
\State $\mathcal A\gets\mathcal T$
\While{$|\mathcal A|>1$}
    \ForAll{$a\in\mathcal A$}
        \State $g_a\gets\Delta_\lambda(a\mid\mathcal A)$
        \Comment{Equation~(\ref{eq:deletion_gain})}
    \EndFor
    \State $a^\star\gets\operatorname*{arg\,max}_{a\in\mathcal A}g_a$
        \Comment{Fixed-order exact ties}
    \If{$g_{a^\star}\leq0$}
        \State \textbf{break}
    \EndIf
    \State $\mathcal A\gets\mathcal A\setminus\{a^\star\}$
\EndWhile
\State \Return $\mathcal A$
\end{algorithmic}
\end{algorithm}

\section{Experiments}
\subsection{Experimental Setup}
\label{sec:experimental_setup}

\textbf{Data and internal evaluation.}
We use 730 annotated clean images from Det-Fly
\citep{zheng2021detfly}, including 146 source images for generation and 584 additional clean images.
For the main experiments, we generate one variant per source image for each of five conditions, resulting in a total of 730 generated images. For internal evaluation, we split the original images into 511 training, 110 validation, and 109 test images. Within these partitions, the 146 source images are allocated as 102/22/22 images, and the 584 additional clean images as 409/88/87 images, respectively. An original image and all its generated variants remain in the same partition.
Training combines the 511 clean images with 102 generated images per selected condition. The fixed validation and test sets contain 220 and 219 images, respectively, and cover clean images and all five conditions, including those omitted from training. The validation-based selection baseline in Section~\ref{sec:selection_baselines} uses internal validation AP to select among same-size condition subsets.

\textbf{External evaluation.}
We train separate detectors using all 730 clean images and 146 generated images per retained condition. We evaluate on a real-world test set and a synthetic test set, comprising 247 images in total. The real-world set contains naturally captured images, combining low-light images from Det-Fly with snowy images selected from DUT Anti-UAV \citep{zhao2022dutuav}. Its scene backgrounds and camera viewpoints differ from those represented in training. The synthetic set from Simuletic
\citep{simuletic_drone_swarm_2025} covers all five candidate conditions and contains multiple UAVs per image, and these fully synthetic scenes differ from our background-edited training images in construction, scene content, UAV appearance, target scale, and number of targets per image.

\textbf{Implementation.}
We use FLUX.2 [dev] \citep{flux-2-2025} for background editing and
COCO-initialized RT-DETRv2-S with a ResNet-18 backbone
\citep{lv2024rtdetrv2improvedbaselinebagoffreebies} for response measurement
and downstream detection. RT-DETRv2-S models use 6,000 successful
optimizer updates and final exponential-moving-average (EMA) weights; generation and training settings appear in
Appendix~\ref{app:all_configurations}.

\textbf{Response measurement and comparisons.}
The shared RT-DETRv2-S detector is trained once on the 409 additional clean images assigned to the internal training partition and then frozen using its final EMA weights.
We estimate the context-response similarity matrix using the 102 generation sources in that same training partition and their five generated variants.
The same selected condition sets are used in both downstream
evaluation protocols.
Clean-only uses original images; Full generation combines clean images with generated images from all five candidate conditions.
We report representative values of $\lambda$ for all distinct terminal sets returned by the backward greedy algorithm as $\lambda$ varies (Tables~\ref{tab:main_detection_results} and~\ref{tab:yolo_selection}).
We use R/S/F/D/L to denote rain/snow/fog/dust/low light.
For comparison, we evaluate all 30 subsets between one and four generated conditions and report their RT-DETRv2-S internal and external results in Appendix~\ref{app:detection_results}.
Within each protocol, the source images, generated images, training recipe, and update budget are shared. The retained conditions determine the size of the training pool and, under uniform image sampling, the clean/generated sampling proportions.

\textbf{Evaluation metrics.}
We report COCO-style AP \citep{lin2014coco} averaged over IoU thresholds from 0.50 to 0.95 in steps of 0.05, on a 0--100 scale.
Internal AP averages six AP scores, computed separately for clean images and each of the five generated conditions.
Within each run, we compute AP separately on the 130-image real set and the 117-image synthetic set.
External AP is the equal-weight mean of these two scores. Tables~\ref{tab:rtdetr_external_domains} and~\ref{tab:yolo_external_domains} report the domain-specific means and sample standard deviations.
The YOLO and short-budget transfer protocols appear in Appendices~\ref{app:yolo_validation} and~\ref{app:response_transfer}.

\subsection{Main Detection Results and Reliability}
\label{sec:main_results}
\label{sec:yolo_evaluation}

Table~\ref{tab:main_detection_results} compares all algorithm outputs with
Clean-only and Full generation. Every selected two- to four-condition set
improves mean AP over both baselines under both protocols.
RSDL has the highest internal mean among these outputs (74.59),
and SDL has the highest external mean (34.88), exceeding Full by
1.53 and 0.80 AP points, respectively. Rain alone improves on Clean-only but falls below Full externally, showing that further pruning can reduce performance.
Across all evaluated subsets, at least one output ranks among the top two
in external AP at each size $K\in\{1,2,3,4\}$
(Appendix~\ref{app:detection_results}).

\begin{table}[htbp]
    \centering
\caption{\textbf{Main detection results with RT-DETRv2-S.}
Mean AP over seeds 0, 1, and 2 under the protocols in
Section~\ref{sec:experimental_setup}.
All distinct algorithm outputs are shown.
$K$ denotes the number of generated conditions.
Bold indicates the highest mean in each AP column among
the rows shown.
Appendix~\ref{app:detection_results} reports results for
all subsets and individual training runs.}
    \label{tab:main_detection_results}
    \small
    \renewcommand{\arraystretch}{0.7}
    \begin{tabular*}{\linewidth}
    {@{\extracolsep{\fill}}lclrr@{}}
        \toprule
        Configuration & $K$ & Retained conditions & Internal AP $\uparrow$ & External AP $\uparrow$ \\
        \midrule
        Clean-only & 0 & -- & 72.23 & 31.93 \\
        Full generation & 5 & All five & 73.06 & 34.08 \\
        \midrule
        Ours, $\lambda=0.3$ & 4 & Rain, Snow, Dust, Low light & \textbf{74.59} & 34.64 \\
        Ours, $\lambda=0.6$ & 3 & Snow, Dust, Low light & 73.49 & \textbf{34.88} \\
        Ours, $\lambda=0.8$ & 3 & Rain, Dust, Low light & 73.80 & 34.36 \\
        Ours, $\lambda=2$ & 2 & Dust, Low light & 73.44 & 34.60 \\
        Ours, $\lambda=4$ & 2 & Rain, Low light & 73.55 & 34.29 \\
        Ours, $\lambda=6$ & 1 & Rain & 73.83 & 33.89 \\
        \bottomrule
    \end{tabular*}
\end{table}

We recompute the response matrix with a frozen YOLO11m detector
and apply the same selection rule under the shared external evaluation
protocol (Appendix~\ref{app:yolo_setup}).
The selected two- to four-condition sets exceed Clean-only by
0.62--0.71 AP points and Full by 1.05--1.14 points
(Table~\ref{tab:yolo_selection}).

\begin{table}[!htbp]
    \centering
    \caption{\textbf{YOLO11m detection results and selection stability.}
    Mean external AP over seeds 0, 1, and 2. Recovery is the percentage of
    10,000 source bootstrap resamples returning the original set
    (Section~\ref{sec:response_selection}). Bold marks the highest AP shown.}
    \label{tab:yolo_selection}
    \small
    \begin{tabular*}{\linewidth}{@{\extracolsep{\fill}}lcclrrr@{}}
        \toprule
        Configuration & $\lambda$ & $K$ & Conditions & AP $\uparrow$ & Rank in $K$ & Recovery (\%) \\
        \midrule
        Clean-only & -- & 0 & -- & 28.53 & -- & -- \\
        Full generation & 0 & 5 & All five & 28.10 & -- & -- \\
        \midrule
        Ours & 0.1 & 4 & RSFD & 29.18 & 1/5 & 99.29 \\
        Ours & 0.3 & 3 & RSD & \textbf{29.24} & 3/10 & 100.00 \\
        Ours & 1 & 2 & RD & 29.15 & 2/10 & 71.28 \\
        \bottomrule
    \end{tabular*}
\end{table}

To match SDL's generated-image exposure, we reduce Full's generated-image
sampling proportion from $1/2$ to $3/8$, retaining all five conditions
and the same update budget. Over seeds 0, 1, and 2, SDL achieves
34.88 external AP versus 32.77 for matched-ratio Full, a gain of
2.11 points (Appendix~\ref{app:matched_ratio}).
We extend SDL versus ordinary Full, SDL versus matched-ratio Full, and
YOLO11m RSD versus ordinary Full to ten additional seeds.
Table~\ref{tab:paired_seed_statistics} summarizes the 13-seed paired gains.
All three mean gains are positive with Holm-adjusted $p<0.05$;
the respective positive-gain counts are 12/13, 13/13, and 11/13.
Appendix~\ref{app:additional_seeds} provides the individual runs and statistical protocol.

\begin{table}[!htbp]
    \centering
    \caption{\textbf{Paired external AP gains across 13 training seeds.}
    Gains and confidence intervals are in AP points.
    Intervals are individual 95\% $t$ confidence intervals;
    $p_{\mathrm{Holm}}$ is Holm-adjusted across three two-sided paired $t$-tests.
    Matched Full uses the same $3/8$ generated-image proportion as SDL.}
    \label{tab:paired_seed_statistics}
    \small
    \begin{tabular*}{\linewidth}
        {@{\extracolsep{\fill}}llrcr@{}}
        \toprule
        Detector & Comparison & Mean gain & 95\% CI & $p_{\mathrm{Holm}}$ \\
        \midrule
        RT-DETRv2-S & SDL $-$ Full
            & 1.293 & [0.474, 2.111] & 0.0118 \\
        RT-DETRv2-S & SDL $-$ Matched Full
            & 1.454 & [0.564, 2.344] & 0.0118 \\
        YOLO11m & RSD $-$ Full
            & 0.742 & [0.095, 1.390] & 0.0280 \\
        \bottomrule
    \end{tabular*}
\end{table}

\textbf{Real and synthetic performance.}
In the reported comparisons against Clean-only, RT-DETRv2-S SDL and
YOLO11m RSD gain 1.04 and 0.22 real-test AP points, respectively,
with larger gains on the synthetic set.
In the 13-run Full comparisons, their real-test gains are 1.15 and 0.50
points, and SDL exceeds matched Full by 0.73 points.
Appendix~\ref{app:additional_seeds} reports the domain-specific means,
sample standard deviations, and run counts.
The smaller real-domain gains over Clean-only motivate further calibration
of weather intensity and image formation in the generated data.

\begingroup
\subsection{Comparison with Same-Size Selection Baselines}
\label{sec:selection_baselines}

We compare condition selection at a fixed subset size $K$ using
uniform random selection, validation-AP-based selection, K-means,
average-linkage hierarchical clustering (HC), and farthest-first
selection (FF). For each detector and $K$, all methods use the same
number of generated images, clean/generated sampling proportion,
downstream training budget, and three seeds (0, 1, 2).
Random selection is averaged exactly over all $\binom{5}{K}$ subsets.
Validation selection maximizes mean internal validation AP;
K-means, HC, and FF use the same training-only response similarities
as our method. Appendix~\ref{app:selection_baselines} specifies the
selection rules and tie handling.

\begin{table}[!htbp]
    \centering
    \caption{\textbf{Comparison with same-size selection baselines.}
    Mean external AP across three training seeds. K-means and HC produce identical subset distributions for these response matrices; tied results are averaged uniformly.}
    \label{tab:selection_baselines}
    \small
    \renewcommand{\arraystretch}{0.7}
    \begin{tabular*}{\linewidth}
        {@{\extracolsep{\fill}}crrrrlr@{}}
        \toprule
        & & & & & \multicolumn{2}{c}{Ours} \\
        \cmidrule(l){6-7}
        $K$ & Random & Validation & K-means/HC & FF
            & Conditions & AP $\uparrow$ \\
        \midrule
        \multicolumn{7}{l}{\textit{RT-DETRv2-S}} \\
        4 & 33.57 & \textbf{34.64} & 33.38 & 32.12
          & RSDL & \textbf{34.64} \\
        3 & 34.22 & 33.93 & 34.39 & 34.39
          & SDL & \textbf{34.88} \\
          &       &       &       &
          & RDL & 34.36 \\
        2 & 33.40 & 33.19 & 32.90 & 33.80
          & DL & \textbf{34.60} \\
          &       &       &       &
          & RL & 34.29 \\
        \midrule
        \multicolumn{7}{l}{\textit{YOLO11m}} \\
        4 & 28.84 & 28.69 & 28.87 & 28.56
          & RSFD & \textbf{29.18} \\
        3 & 28.77 & \textbf{29.24} & \textbf{29.24} & 28.49
          & RSD & \textbf{29.24} \\
        2 & 28.80 & 28.95 & 29.13 & 29.13
          & RD & \textbf{29.15} \\
        \bottomrule
    \end{tabular*}
\end{table}

All selected subsets in Table~\ref{tab:selection_baselines}
exceed their same-size random expectations. Compared with
validation-based selection, six achieve higher external AP
and two select the same subset.

At $K=4$, our method exceeds the uniformly tie-averaged K-means/HC baselines
by 1.26 AP for RT-DETRv2-S and 0.31 AP for YOLO11m.
Clustering pairs snow with fog for RT-DETRv2-S and dust with low light
for YOLO11m, yielding RSDL/RFDL and RSFD/RSFL, respectively.
Within each pair, coverage is equal but redundancy differs because the
representatives overlap differently with the other retained conditions.
For RT-DETRv2-S, both sets have coverage 4.6183, while their redundancy
is 1.7664 and 1.7863, respectively.
Our method selects the lower-redundancy RSDL and RSFD sets
(Appendix~\ref{app:selection_baselines}, Table~\ref{tab:baseline_k4}).
For YOLO11m at $K=3$, both our method and clustering select RSD
(29.24 AP); at $K=2$, RD achieves 29.15 AP versus 29.13 for clustering.
\endgroup

\Needspace{12\baselineskip}
\subsection{Detector-Response Relationships and Selection Stability}
\label{sec:response_selection}

\begin{wrapfigure}{r}{0.46\textwidth}
    \centering
    \includegraphics[width=\linewidth]{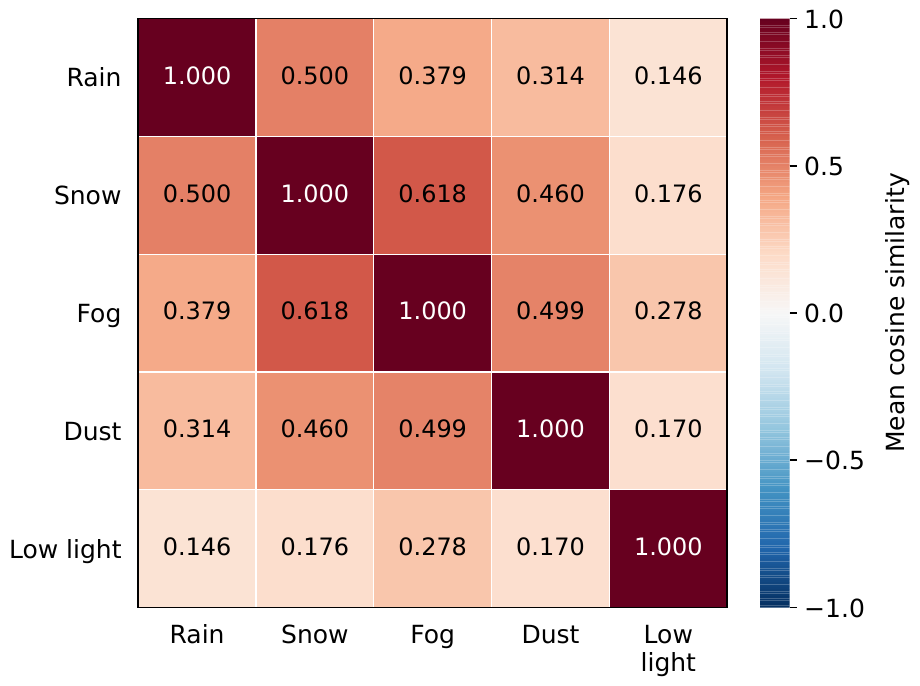}
    \caption{\textbf{RT-DETRv2-S response similarity.}
    Mean within-source cosine similarity of generated-minus-clean
    context responses over 102 training sources.}
    \label{fig:response_similarity}
\end{wrapfigure}

The RT-DETRv2-S matrix (Figure~\ref{fig:response_similarity}) shows the
strongest alignment between snow and fog, while low light has weaker
alignment with the other conditions.

\begin{figure}[!htbp]
    \centering
    \includegraphics[width=0.52\linewidth]{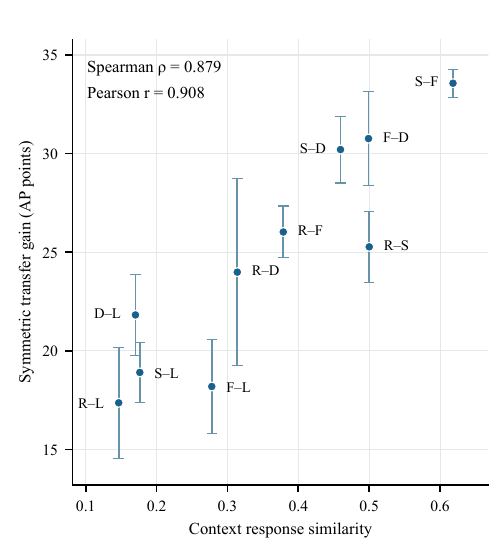}
    \caption{\textbf{Response similarity and cross-condition transfer.}
    Each point is one of the ten unordered condition pairs.
    Symmetric transfer gains average both directions and training seeds 1, 2, and 3;
    error bars show the sample standard deviation across these seeds.}
    \label{fig:response_transfer_scatter}
\end{figure}

\textbf{Cross-condition transfer.}
We compare these similarities with gains from single-condition training.
Each auxiliary RT-DETRv2-S model uses 102 clean--generated pairs for one
condition; the control uses duplicated clean sources.
Transfer gain is the AP difference from the control when evaluating
under another condition.
We average both transfer directions for each pair and then across three training seeds.
Figure~\ref{fig:response_transfer_scatter} shows a positive association with
response similarity (Spearman $\rho=0.879$; Pearson $r=0.908$), supporting
the task relevance of the measured relationships.
Appendix~\ref{app:response_transfer} gives the short-budget training protocol,
directed transfer matrix, and per-seed correlations.

\clearpage
With fixed training response matrices, SDL and RSD remain unchanged over
$\lambda\approx0.5205$--$0.6795$ for RT-DETRv2-S and
$0.1962$--$0.9283$ for YOLO11m, respectively.
For RT-DETRv2-S at $K=3$, the default in Section~\ref{sec:condition_selection}
chooses SDL for its higher coverage ($\lambda=0.6$);
users prioritizing lower redundancy in advance can choose RDL ($\lambda=0.8$).
The deletion paths appear in Appendices~\ref{app:rtdetr_selection_paths}
and~\ref{app:yolo_selection}.
For YOLO11m, we also draw 10,000 bootstrap resamples of the 102 training
sources, keeping each source's five variants together.
We recompute the response matrix and selected set at each fixed $\lambda$.
Table~\ref{tab:yolo_selection} reports recovery rates for the original sets:
RSFD and RSD are recovered in nearly all resamples, while RD is recovered
in 71.28\%; the remaining resamples retain snow alongside rain and dust.
Appendix~\ref{app:yolo_selection} presents source-wise similarity distributions
and the full output frequencies.

The strongest alignment is dust--low light for YOLO11m ($0.823$), versus
snow--fog for RT-DETRv2-S ($0.618$). For the reported pruned sets, the same
rule applied to each full matrix first removes low light and fog, respectively (Appendices~\ref{app:yolo_setup} and~\ref{app:yolo_selection}).

\subsection{Target Preservation in Two-Stage Decoupled Generation}
\label{sec:target_preservation}

\begin{figure}[!htb]
    \centering

    \includegraphics[width=\linewidth]{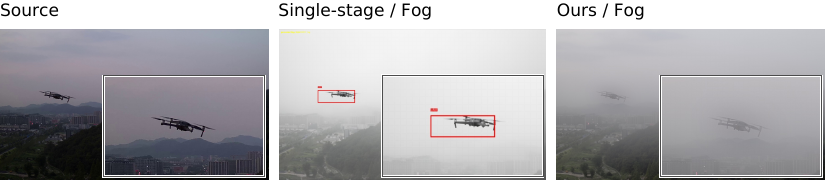}
    \par\smallskip
    {\small (a) Same-source fog comparison\par}

    \medskip

    \includegraphics[width=\linewidth]{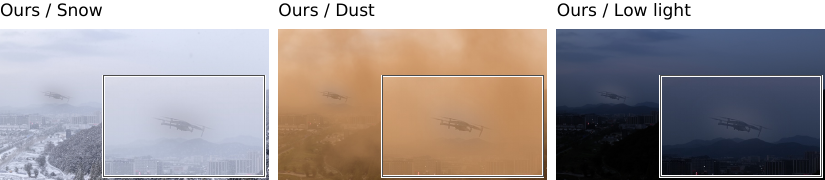}
    \par\smallskip
    {\small (b) Additional two-stage outputs\par}

    \caption{\textbf{Target preservation during conditional generation.}
    (a) Source image and corresponding outputs for fog from single-stage editing and our two-stage method. 
    (b) Two-stage outputs of snow, dust, and low-light from the same source image. }
    \label{fig:target_preservation}
\end{figure}

Figure~\ref{fig:target_preservation}(a) compares fog outputs from the same source.
Single-stage editing changes the UAV's tilt and body shape.
Appendix~\ref{app:single_stage_examples} presents nine single-stage trial outputs, including target displacement, enlargement, and additional UAV generation that make the source annotations inconsistent with the edited images.

The two-stage examples retain recognizable UAV outlines and positions
while changing the surrounding appearance (Figure~\ref{fig:target_preservation}).
Appendix~\ref{app:generator_transfer} presents an application of the same
pipeline with a second editor, FLUX.2-klein-base-9B.

\section{Conclusion}
\label{sec:conclusion}

We presented detector-guided condition selection for UAV
generative augmentation.
Two-stage generation provides paired images with reusable
annotations, and context-response similarities guide a
coverage--redundancy objective.
Experiments with RT-DETRv2-S and YOLO11m show that selected
two- to four-condition sets improve external mean AP over Full generation
and exceed the expected AP of uniform random selection at the same subset size.
These results show that detector-response relationships can
guide the composition of generative augmentation.

\clearpage

\subsection*{AI use statement}

In this work, we used models such as Flux.2-dev to generate synthetic datasets and LLM-based tools to assist with implementing parts of our method. We also used translation software to assist with translation. Additionally, AI tools were used to identify relevant literature and to edit and polish the manuscript. All generated images underwent manual review, and we performed the quality assessment and qualitative analysis ourselves. All AI-assisted code, AI-suggested references, and AI-assisted manuscript edits were also manually reviewed. We take responsibility for the final content of this work.

\subsection*{Reproducibility statement}

Our code is provided in the supplementary material.

\bibliography{iclr2027_conference}

@inproceedings{chen2024geodiffusion,
  author = {Chen, Kai and Xie, Enze and Chen, Zhe and Wang, Yibo and HONG, Lanqing and Li, Zhenguo and Yeung, Dit-Yan},
 booktitle = {International Conference on Learning Representations},
 editor = {B. Kim and Y. Yue and S. Chaudhuri and K. Fragkiadaki and M. Khan and Y. Sun},
 pages = {8979--9001},
 title = {{GeoDiffusion}: Text-Prompted Geometric Control for Object Detection Data Generation},
 url = {https://proceedings.iclr.cc/paper_files/paper/2024/file/25886d7a7cf4e33fd44072a0cd81bf30-Paper-Conference.pdf},
 volume = {2024},
 year = {2024}
}

@article{tremblay2021rainrendering,
  title = {Rain Rendering for Evaluating and Improving Robustness to Bad Weather},
  author = {Tremblay, Maxime and Halder, Shirsendu Sukanta and de Charette, Raoul and Lalonde, Jean-Fran\c{c}ois},
  journal = {International Journal of Computer Vision},
  volume = {129},
  number = {2},
  pages = {341--360},
  year = {2021},
  doi = {10.1007/s11263-020-01366-3},
  url = {https://doi.org/10.1007/s11263-020-01366-3}
}

@article{qian2025weatherdg,
  author={Qian, Chenghao and Guo, Yuhu and Mo, Yuhong and Li, Wenjing},
  journal={IEEE Robotics and Automation Letters}, 
  title={{WeatherDG}: {LLM}-Assisted Procedural Weather Generation for Domain-Generalized Semantic Segmentation}, 
  year={2025},
  volume={10},
  number={6},
  pages={5919-5926},
  doi={10.1109/LRA.2025.3559821}}

@article{zheng2021detfly,
  author={Zheng, Ye and Chen, Zhang and Lv, Dailin and Li, Zhixing and Lan, Zhenzhong and Zhao, Shiyu},
  journal={IEEE Robotics and Automation Letters}, 
  title={Air-to-Air Visual Detection of Micro-{UAVs}: An Experimental Evaluation of Deep Learning}, 
  year={2021},
  volume={6},
  number={2},
  pages={1020-1027},
  doi={10.1109/LRA.2021.3056059}}

@article{munir2024uavdistortions,
  AUTHOR = {Munir, Adnan and Siddiqui, Abdul Jabbar and Anwar, Saeed and El-Maleh, Aiman and Khan, Ayaz H. and Rehman, Aqsa},
TITLE = {Impact of Adverse Weather and Image Distortions on Vision-Based {UAV} Detection: A Performance Evaluation of Deep Learning Models},
JOURNAL = {Drones},
VOLUME = {8},
YEAR = {2024},
NUMBER = {11},
PAGES = {638},
URL = {https://www.mdpi.com/2504-446X/8/11/638},
ISSN = {2504-446X},
DOI = {10.3390/drones8110638}
}

@inproceedings{mishra2022task2sim,
  author    = {Mishra, Samarth and Panda, Rameswar and Phoo, Cheng Perng and Chen, Chun-Fu (Richard) and Karlinsky, Leonid and Saenko, Kate and Saligrama, Venkatesh and Feris, Rogerio S.},
    title     = {{Task2Sim}: Towards Effective Pre-Training and Transfer From Synthetic Data},
    booktitle = {Proceedings of the IEEE/CVF Conference on Computer Vision and Pattern Recognition (CVPR)},
    month     = {June},
    year      = {2022},
    pages     = {9194-9204}
}

@inproceedings{wang2024detdiffusion,
  author    = {Wang, Yibo and Gao, Ruiyuan and Chen, Kai and Zhou, Kaiqiang and Cai, Yingjie and Hong, Lanqing and Li, Zhenguo and Jiang, Lihui and Yeung, Dit-Yan and Xu, Qiang and Zhang, Kai},
    title     = {{DetDiffusion}: Synergizing Generative and Perceptive Models for Enhanced Data Generation and Perception},
    booktitle = {Proceedings of the IEEE/CVF Conference on Computer Vision and Pattern Recognition (CVPR)},
    month     = {June},
    year      = {2024},
    pages     = {7246-7255}
}

@inproceedings{teeti2022visionweather,
  title={Vision in adverse weather: Augmentation using {CycleGANs} with various object detectors for robust perception in autonomous racing},
  author={Izzeddin Teeti and Valentina Musat and Salman Khan and Alexander Rast and Fabio Cuzzolin and Andrew Bradley},
  booktitle={ICML Workshop on Safe Learning for Autonomous Driving},
  year={2022},
  url={https://izzeddin.net/publication/22_icml_cyclegan/}
}

@inproceedings{zhu2026intrinsicweather,
  author    = {Zhu, Yixin and Zhu, Zuo-Liang and Yang, Jian and Ha\v{s}an, Milo\v{s} and Xie, Jin and Wang, Beibei},
    title     = {{IntrinsicWeather}: Controllable Weather Editing in Intrinsic Space},
    booktitle = {Proceedings of the IEEE/CVF Conference on Computer Vision and Pattern Recognition (CVPR)},
    month     = {June},
    year      = {2026},
    pages     = {30772-30781}
}

@misc{ning2026realweather,
  title={{RealWeather}: Realistic and Scene-Faithful Weather Translation with Driving World Models}, 
      author={Yuwei Ning and Liangzhi Wang and Yi Xiao and Zhenhua Wu and Yun Pang and Mingkun Chang and Jichang Li and Guanbin Li},
      year={2026},
      eprint={2608.02953},
      archivePrefix={arXiv},
      primaryClass={cs.CV},
      url={https://arxiv.org/abs/2608.02953}, 
}

@inproceedings{zhu2024odgen,
  author = {Zhu, Jingyuan and Li, Shiyu and Liu, Yuxuan and Yuan, Jian and Huang, Ping and Shan, Jiulong and Ma, Huimin},
 booktitle = {Advances in Neural Information Processing Systems},
 doi = {10.52202/079017-2031},
 editor = {A. Globerson and L. Mackey and D. Belgrave and A. Fan and U. Paquet and J. Tomczak and C. Zhang},
 pages = {63599--63633},
 publisher = {Curran Associates, Inc.},
 title = {{ODGEN}: Domain-specific Object Detection Data Generation with Diffusion Models},
 url = {https://proceedings.neurips.cc/paper_files/paper/2024/file/743771397cef2aa0ef497c428c3a46b7-Paper-Conference.pdf},
 volume = {37},
 year = {2024}
}

@inproceedings{li2026uavgen,
  author    = {Li, Wenhao and Wu, Zimeng and Wu, Yu and Fu, Zehua and Chen, Jiaxin},
    title     = {Visual Prototype Conditioned Focal Region Generation for {UAV}-Based Object Detection},
    booktitle = {Proceedings of the IEEE/CVF Conference on Computer Vision and Pattern Recognition (CVPR)},
    month     = {June},
    year      = {2026},
    pages     = {3772-3782}
}

@inproceedings{gurbindo2025weatheraugmentation,
  author={Gurbindo, Unai and Brando, Axel and Abella, Jaume and König, Caroline},
  booktitle={2025 International Joint Conference on Neural Networks (IJCNN)}, 
  title={Object detection in adverse weather conditions for autonomous vehicles using {Instruct Pix2Pix}}, 
  year={2025},
  volume={},
  number={},
  pages={1-8},
  doi={10.1109/IJCNN64981.2025.11228623}}

@InProceedings{Kirillov_2023_ICCV,
  author    = {Kirillov, Alexander and Mintun, Eric and Ravi, Nikhila and Mao, Hanzi and Rolland, Chloe and Gustafson, Laura and Xiao, Tete and Whitehead, Spencer and Berg, Alexander C. and Lo, Wan-Yen and Dollar, Piotr and Girshick, Ross},
    title     = {Segment Anything},
    booktitle = {Proceedings of the IEEE/CVF International Conference on Computer Vision (ICCV)},
    month     = {October},
    year      = {2023},
    pages     = {4015-4026}
}

@InProceedings{pmlr-v37-wei15,
  title = 	 {Submodularity in Data Subset Selection and Active Learning},
  author = 	 {Wei, Kai and Iyer, Rishabh and Bilmes, Jeff},
  booktitle = 	 {Proceedings of the 32nd International Conference on Machine Learning},
  pages = 	 {1954--1963},
  year = 	 {2015},
  editor = 	 {Bach, Francis and Blei, David},
  volume = 	 {37},
  series = 	 {Proceedings of Machine Learning Research},
  address = 	 {Lille, France},
  month = 	 {07--09 Jul},
  publisher =    {PMLR},
  url = 	 {https://proceedings.mlr.press/v37/wei15.html},
}

@article{zhao2022dutuav,
   author={Zhao, Jie and Zhang, Jingshu and Li, Dongdong and Wang, Dong},
  journal={IEEE Transactions on Intelligent Transportation Systems}, 
  title={Vision-Based Anti-{UAV} Detection and Tracking}, 
  year={2022},
  volume={23},
  number={12},
  pages={25323-25334},
  doi={10.1109/TITS.2022.3177627}}

@misc{simuletic_drone_swarm_2025,
  author = {{Simuletic Team}},
  title = {Simuletic Synthetic Drone Swarm \& Saturation Attack Dataset},
  year = {2025},
  howpublished = {Dataset},
  url = {https://huggingface.co/datasets/Simuletic/Military-Drone-Swarm-Saturation-Attack-Dataset}
}

@misc{lv2024rtdetrv2improvedbaselinebagoffreebies,
  title={{RT-DETRv2}: Improved Baseline with Bag-of-Freebies for Real-Time Detection Transformer}, 
      author={Wenyu Lv and Yian Zhao and Qinyao Chang and Kui Huang and Guanzhong Wang and Yi Liu},
      year={2024},
      eprint={2407.17140},
      archivePrefix={arXiv},
      primaryClass={cs.CV},
      url={https://arxiv.org/abs/2407.17140}, 
}

@misc{bfl2026flux2klein,
  author = {{Black Forest Labs}},
  title = {{FLUX.2 [klein]: Towards Interactive Visual Intelligence}},
  year = {2026},
  month = jan,
  howpublished = {\url{https://bfl.ai/blog/flux2-klein-towards-interactive-visual-intelligence}}
}

@misc{flux-2-2025,
  author = {{Black Forest Labs}},
  title = {{FLUX.2: Frontier Visual Intelligence}},
  year = {2025},
  howpublished = {\url{https://bfl.ai/blog/flux-2}}
}

@inproceedings{lin2014coco,
  author = {Lin, Tsung-Yi and Maire, Michael and Belongie, Serge and Hays, James and Perona, Pietro and Ramanan, Deva and Doll{\'a}r, Piotr and Zitnick, C. Lawrence},
  title = {Microsoft {COCO}: Common Objects in Context},
  booktitle = {Computer Vision -- ECCV 2014},
  year = {2014},
  pages = {740--755},
  doi = {10.1007/978-3-319-10602-1_48},
  url = {https://doi.org/10.1007/978-3-319-10602-1_48}
}

@misc{lenhard2026beyond,
   title={Beyond Clear Skies: Synthetic Seasonal and Weather Variations for Real-World Drone Detection}, 
      author={Tamara R. Lenhard and Andreas Weinmann and Tobias Koch},
      year={2026},
      eprint={2608.16191},
      archivePrefix={arXiv},
      primaryClass={cs.CV},
      url={https://arxiv.org/abs/2608.16191}, 
}

@inproceedings{guo2025neptunex,
 author = {Guo, Yu and He, Shengfeng and Lu, Yuxu and An, Haonan and Tao, Yihang and Zhu, Huilin and Liu, Jingxian and Fang, Yuguang},
 booktitle = {Advances in Neural Information Processing Systems},
 doi = {10.52202/085713-4903},
 editor = {D. Belgrave and C. Zhang and H. Lin and R. Pascanu and P. Koniusz and M. Ghassemi and N. Chen},
 pages = {146587--146614},
 publisher = {Curran Associates, Inc.},
 title = {{Neptune-X}: Active {X}-to-Maritime Generation for Universal Maritime Object Detection},
 url = {https://proceedings.neurips.cc/paper_files/paper/2025/file/d7b0baefb84b8ddf6fbf6ec0f5d4fda3-Paper-Conference.pdf},
 volume = {38, Main Conference},
 year = {2025}
}

@inproceedings{mintun2021augmentationcorruption,
 author = {Mintun, Eric and Kirillov, Alexander and Xie, Saining},
 booktitle = {Advances in Neural Information Processing Systems},
 editor = {M. Ranzato and A. Beygelzimer and Y. Dauphin and P.S. Liang and J. Wortman Vaughan},
 pages = {3571--3583},
 publisher = {Curran Associates, Inc.},
 title = {On Interaction Between Augmentations and Corruptions in Natural Corruption Robustness},
 url = {https://proceedings.neurips.cc/paper_files/paper/2021/file/1d49780520898fe37f0cd6b41c5311bf-Paper.pdf},
 volume = {34},
 year = {2021}
}

@article{hsiang2024corruption,
  author = {Hsiang, Huang and Chen, Yung-Yuan},
  title = {Development of an Effective Corruption-Related Scenario-Based Testing Approach for Robustness Verification and Enhancement of Perception Systems in Autonomous Driving},
  journal = {Sensors},
  volume = {24},
  number = {1},
  pages = {301},
  year = {2024},
  doi = {10.3390/s24010301},
  url = {https://www.mdpi.com/1424-8220/24/1/301}
}

@inproceedings{lv2023detrs,
  author    = {Zhao, Yian and Lv, Wenyu and Xu, Shangliang and Wei, Jinman and Wang, Guanzhong and Dang, Qingqing and Liu, Yi and Chen, Jie},
    title     = {{DETRs} Beat {YOLOs} on Real-time Object Detection},
    booktitle = {Proceedings of the IEEE/CVF Conference on Computer Vision and Pattern Recognition (CVPR)},
    month     = {June},
    year      = {2024},
    pages     = {16965-16974}
}

@misc{yolo11_ultralytics,
    author = {Glenn Jocher and Jing Qiu},
  title = {Ultralytics {YOLO11}},
  version = {11.0.0},
  year = {2024},
  url = {https://github.com/ultralytics/ultralytics},
  orcid = {0000-0001-5950-6979, 0000-0003-3783-7069},
  license = {AGPL-3.0}
}
\bibliographystyle{iclr2027_conference}

\clearpage
\appendix

\section{Additional Evaluation with YOLO11m}
\label{app:yolo_validation}

\subsection{Experimental Setup and Response Features}
\label{app:yolo_setup}

The training pools and evaluation protocol follow Section~\ref{sec:experimental_setup}. Starting from COCO-pretrained weights, each detector is trained with AdamW, batch size 16, and an initial learning rate of $3\times10^{-4}$ for 5,500 successful optimizer updates. The learning-rate schedule uses 300 warmup updates followed by cosine decay defined for a 9,000-update run; training uses the first 5,500 updates of this schedule. Images are resized to \(960\times960\) without random augmentation, and evaluation uses the final EMA weights. Mixed-precision training computes CIoU geometry in FP32. For response measurement, we freeze a separate detector trained on the 409 additional clean training images at its final EMA endpoint and compute similarities on the same 102 sources and their generated variants. We use an internal activation in the stride-16 P4 neck fusion block
of YOLO11m \citep{yolo11_ultralytics}.
As in RT-DETRv2-S, the measurement uses a detection-trained spatial representation within cross-scale fusion, before prediction-specific
heads. YOLO pooling uses the full image outside the target-protection region, rather than the target-centered window used for RT-DETRv2-S. In both cases, background pooling specifies where features are read;
their receptive fields can still include the UAV. We measure generated-minus-clean feature changes and average within-source cosine similarities across sources.

\subsection{Response Matrix and Condition Selection}
\label{app:yolo_selection}

\begin{figure}[htbp]
    \centering
    \includegraphics[width=0.50\linewidth]{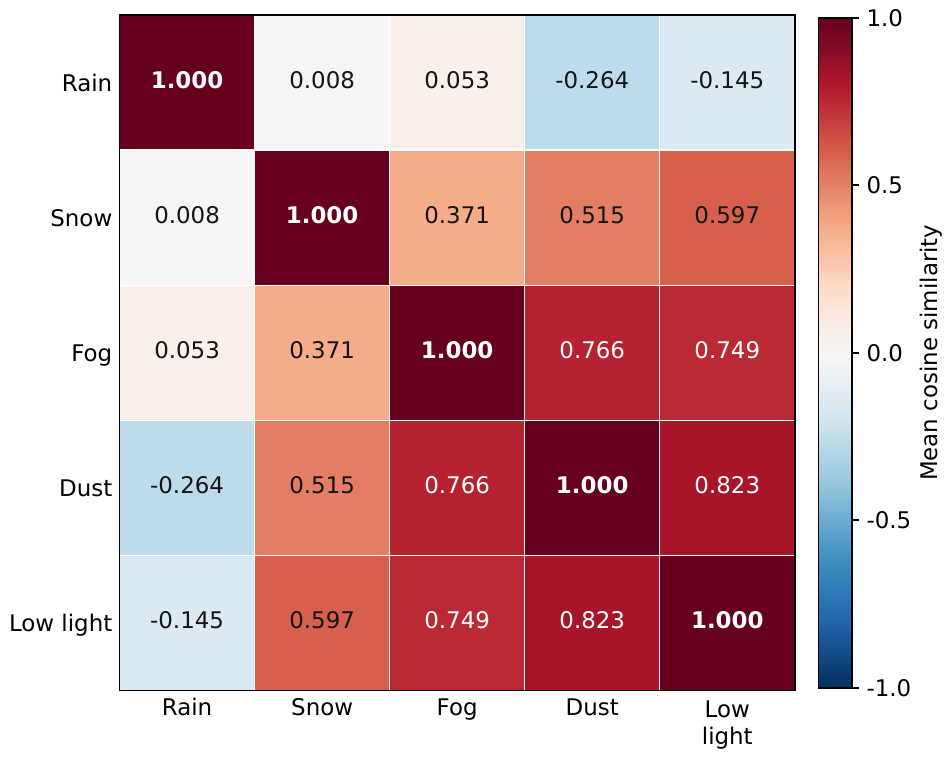}
    \caption{\textbf{YOLO context-response similarity matrix.}
Each entry is the mean cosine similarity between
generated-minus-clean background-pooled feature responses
for a pair of conditions, computed within each of
102 training source images and averaged across sources.}
    \label{fig:yolo_response_similarity}
\end{figure}

Figure~\ref{fig:yolo_response_similarity} shows the YOLO
context-response similarity matrix.
Dust and low light have the largest off-diagonal similarity (0.823),
followed by fog--dust (0.766) and fog--low light (0.749).
Rain is weakly aligned with snow (0.008) and fog (0.053), and negatively
aligned with dust ($-0.264$) and low light ($-0.145$).
The response ordering differs from RT-DETRv2-S
(Figure~\ref{fig:response_similarity}), reflecting their respective
detector representations and pooling supports.

We apply the objective in Equation~(\ref{eq:selection_objective}) and
the same backward greedy rule to this matrix, retaining signed
similarities without clipping them to zero.
Negative pairs reduce the signed redundancy sum $R(\mathcal A)$ and
therefore favor retaining oppositely directed responses.
Table~\ref{tab:yolo_selection} in Section~\ref{sec:yolo_evaluation} reports all distinct terminal sets. Each run restarts from all five conditions using the full-precision matrix and the same tie-breaking order. The deletion sequences are L at $\lambda=0.1$, L $\rightarrow$ F at $\lambda=0.3$, and L $\rightarrow$ F $\rightarrow$ S at $\lambda=1$.

\begingroup
Figure~\ref{fig:yolo_source_variability} shows the distributions of
within-source similarities across the 102 training images.
The sample standard deviation ranges from $0.063$ for
dust--low light to $0.386$ for snow--fog.
Dust--low light similarity is positive for all 102 sources.

\begin{figure}[!htbp]
    \centering
    \includegraphics[width=\linewidth]
        {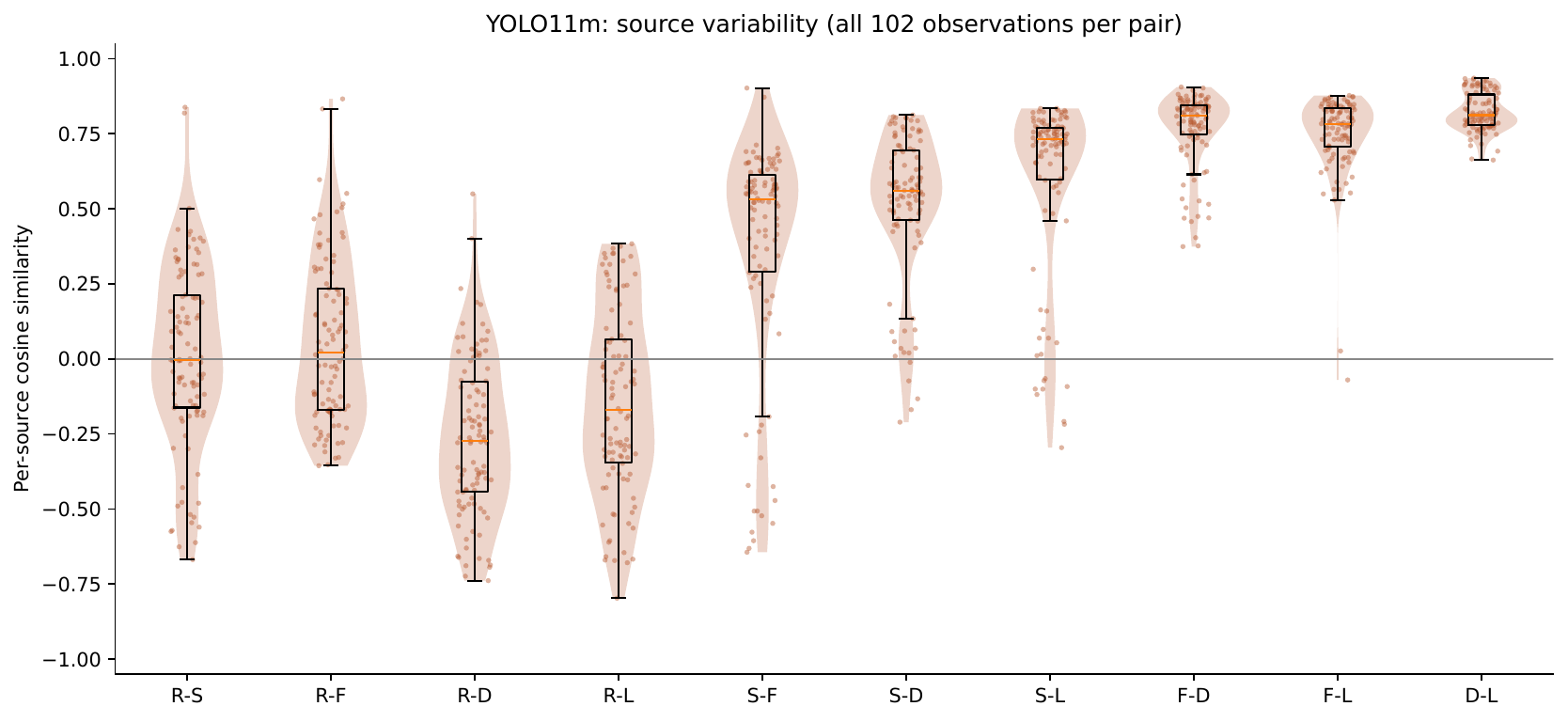}
    \caption{\textbf{YOLO11m condition similarities across source images.}
    Each point represents the within-source cosine similarity for one
    of the 102 training images.
    Boxes show medians and interquartile ranges, and violins show
    estimated densities.
    R/S/F/D/L denote rain/snow/fog/dust/low light.}
    \label{fig:yolo_source_variability}
\end{figure}

To assess how source variation affects condition selection, we keep
the YOLO11m detector fixed and draw 10,000 bootstrap resamples
with resampling seed 2026111105.
Each resample contains 102 source indices drawn with replacement,
with all five condition variants kept together for each sampled source.
We recompute the mean of the within-source similarities and rerun
the backward greedy algorithm at
$\lambda\in\{0.1,0.3,1\}$, using the original stopping and
tie-breaking rules.
Table~\ref{tab:yolo_selection} reports recovery rates in the main text.

At $\lambda=0.3$, every resample deletes low light and then fog
before stopping at RSD.
At $\lambda=0.1$, the remaining $0.71\%$ of resamples retain all
five conditions.
At $\lambda=1$, rain and dust are retained in every resample,
while snow is also retained in $28.72\%$ of resamples.
\endgroup

\subsection{External Detection Results}
\label{app:yolo_external_results}

Table~\ref{tab:yolo_external_all_subsets} reports the external AP for all 32 training configurations, including the results for each seed and the mean across seeds.

\begingroup
\small
\setlength{\tabcolsep}{7pt}
\setlength{\LTleft}{\fill}
\setlength{\LTright}{\fill}
\begin{longtable}{@{}rlrrrr@{}}
    \caption{\textbf{YOLO11m external AP for all 32 configurations.}
    Mean is computed over seeds 0, 1, and 2. Rank is defined separately
    for each condition count $K$; the two baselines are unranked.
    $\dagger$ marks representative outputs from Table~\ref{tab:yolo_selection}.
    Bold marks the highest external mean within each $K$.}
    \label{tab:yolo_external_all_subsets}\\
    \toprule
    Rank & Conditions & Seed 0 & Seed 1 & Seed 2 & Mean \\
    \midrule
    \endfirsthead
    \multicolumn{6}{c}{\tablename\ \thetable{} -- continued}\\
    \toprule
    Rank & Conditions & Seed 0 & Seed 1 & Seed 2 & Mean \\
    \midrule
    \endhead
    \midrule
    \multicolumn{6}{r}{Continued on next page}\\
    \endfoot
    \bottomrule
    \endlastfoot
    \multicolumn{6}{l}{\textit{Baselines}}\\*
    --- & Clean-only & 28.37 & 28.42 & 28.80 & 28.53 \\
    --- & Full generation$^{\dagger}$ & 28.12 & 27.60 & 28.57 & 28.10 \\
    \midrule
    \multicolumn{6}{l}{\textit{$K=4$ generated conditions}}\\*
    1 & R,S,F,D$^{\dagger}$ & 28.48 & 29.86 & 29.19 & \textbf{29.18} \\
    2 & S,F,D,L & 29.02 & 28.57 & 29.60 & 29.06 \\
    3 & R,F,D,L & 28.62 & 28.25 & 29.29 & 28.72 \\
    4 & R,S,D,L & 28.34 & 29.32 & 28.40 & 28.69 \\
    5 & R,S,F,L & 28.08 & 29.44 & 28.16 & 28.56 \\
    \midrule
    \multicolumn{6}{l}{\textit{$K=3$ generated conditions}}\\*
    1 & S,F,D & 28.95 & 30.32 & 30.32 & \textbf{29.86} \\
    2 & S,D,L & 28.59 & 30.28 & 29.49 & 29.45 \\
    3 & R,S,D$^{\dagger}$ & 29.68 & 29.24 & 28.80 & 29.24 \\
    4 & R,S,F & 29.31 & 27.74 & 29.93 & 28.99 \\
    5 & R,F,D & 28.04 & 28.98 & 29.31 & 28.77 \\
    6 & S,F,L & 29.12 & 27.76 & 29.13 & 28.67 \\
    7 & R,S,L & 27.66 & 30.02 & 27.78 & 28.49 \\
    8 & F,D,L & 28.41 & 27.95 & 28.83 & 28.39 \\
    9 & R,D,L & 26.50 & 28.76 & 28.56 & 27.94 \\
    10 & R,F,L & 28.14 & 27.47 & 28.17 & 27.93 \\
    \midrule
    \multicolumn{6}{l}{\textit{$K=2$ generated conditions}}\\*
    1 & S,D & 29.07 & 29.70 & 30.68 & \textbf{29.81} \\
    2 & R,D$^{\dagger}$ & 29.80 & 29.66 & 27.99 & 29.15 \\
    3 & R,L & 29.97 & 28.56 & 28.88 & 29.13 \\
    4 & F,D & 28.00 & 29.12 & 29.74 & 28.95 \\
    5 & S,F & 28.31 & 28.74 & 29.63 & 28.89 \\
    6 & F,L & 28.75 & 29.02 & 28.65 & 28.81 \\
    7 & R,F & 28.68 & 30.45 & 27.00 & 28.71 \\
    8 & R,S & 27.04 & 29.43 & 29.23 & 28.56 \\
    9 & S,L & 27.69 & 29.80 & 28.13 & 28.54 \\
    10 & D,L & 27.11 & 27.91 & 27.19 & 27.40 \\
    \midrule
    \multicolumn{6}{l}{\textit{$K=1$ generated conditions}}\\*
    1 & S & 27.86 & 29.26 & 30.28 & \textbf{29.14} \\
    2 & F & 28.17 & 29.43 & 29.66 & 29.09 \\
    3 & D & 28.51 & 28.15 & 28.96 & 28.54 \\
    4 & R & 28.14 & 27.88 & 29.28 & 28.43 \\
    5 & L & 26.97 & 28.80 & 27.36 & 27.71 \\
\end{longtable}
\endgroup

\begin{table}[H]
    \centering
    \caption{\textbf{YOLO11m external AP by test domain.}
Values are means $\pm$ sample standard deviations.
RSD uses 13 training runs; all other rows use seeds 0, 1, and 2.
The paired 13-run comparison against Full generation
is reported in Table~\ref{tab:extended_full_domains}.
External AP averages real and synthetic AP within each run.}
    \label{tab:yolo_external_domains}
    \small
    \renewcommand{\arraystretch}{0.7}
    \begin{tabular*}{\linewidth}
        {@{\extracolsep{\fill}}clrrr@{}}
        \toprule
        $K$ & Training configuration
            & Real AP $\uparrow$
            & Synthetic AP $\uparrow$
            & External AP $\uparrow$ \\
        \midrule
        0 & Clean-only
          & $32.69 \pm 0.51$
          & $24.37 \pm 0.83$
          & $28.53 \pm 0.23$ \\
        5 & Full generation
        & $30.74 \pm 0.85$
        & $25.45 \pm 1.15$
        & $28.10 \pm 0.49$ \\
        \midrule
        4 & RSFD
          & $32.05 \pm 1.19$
          & $26.30 \pm 0.24$
          & $29.18 \pm 0.69$ \\
        3 & RSD
          & $31.77 \pm 1.01$
          & $26.75 \pm 0.87$
          & $29.26 \pm 0.49$ \\
        2 & RD
          & $32.89 \pm 0.66$
          & $25.41 \pm 1.36$
          & $29.15 \pm 1.01$ \\
        \bottomrule
    \end{tabular*}
\end{table}

\clearpage
\section{Per-Seed Detection Results In Main Experiments}
\label{app:detection_results}
\subsection{Results for All Training Configurations}
\label{app:all_configurations}

\textbf{Implementation.}
For the main experiments, we use FLUX.2 [dev] \citep{flux-2-2025} for background editing at a resolution of $1024\times576$, with 28 inference steps and a guidance scale of 3.0. The main experiments use RT-DETRv2-S with a ResNet-18 backbone \citep{lv2024rtdetrv2improvedbaselinebagoffreebies} for both the frozen and downstream detectors, initialized from the same COCO-pretrained weights. The frozen detector and the main comparison models are fitted independently for 6,000 successful optimizer updates using AdamW, a batch size of 16, and a learning rate and weight decay of $10^{-4}$. The learning rate is warmed up for
300 updates and reduced by a factor of 10 at update 4,500. Images are resized to $960\times960$ without additional random image augmentation and are uniformly sampled from shuffled training images. We use mixed precision and evaluate the final exponential-moving-average (EMA) weights.

Table~\ref{tab:per_seed_aggregate_ap} reports the results for Clean-only, Full generation, and the 30 subsets containing between one and four generated conditions.
Within each $K$, subsets are ranked in descending order of the average external AP, calculated from the seed scores. 
The internal and external results come from separate model fittings, even when their seed identifiers coincide. All scores are expressed as  AP on the 0--100 scale. R/S/F/D/L denote rain/snow/fog/dust/low light. A dagger ($\dagger$) marks a terminal set returned for a representative value of $\lambda$ in Table~\ref{tab:condition_selection}. Full generation is also the $\lambda=0$ output.

\begingroup
\small
\setlength{\tabcolsep}{3pt}
\setlength{\LTleft}{\fill}
\setlength{\LTright}{\fill}
\begin{longtable}{@{}rlrrrrrrrr@{}}
    \caption{\textbf{Per-seed aggregate AP and within-size external rankings.}
Rank is defined separately for each condition count $K$;
the two baselines are unranked.
$\dagger$ marks algorithm outputs.
Bold marks the highest external mean within each $K$.}
    \label{tab:per_seed_aggregate_ap}\\
    \toprule
        & & \multicolumn{4}{c}{Internal AP} & \multicolumn{4}{c}{External AP} \\
        \cmidrule(lr){3-6}\cmidrule(lr){7-10}
        Rank & Conditions & Seed 0 & Seed 1 & Seed 2 & Mean & Seed 0 & Seed 1 & Seed 2 & Mean \\
        \midrule
    \endfirsthead
    \multicolumn{10}{c}{\tablename\ \thetable{} -- continued}\\
    \toprule
        & & \multicolumn{4}{c}{Internal AP} & \multicolumn{4}{c}{External AP} \\
        \cmidrule(lr){3-6}\cmidrule(lr){7-10}
        Rank & Conditions & Seed 0 & Seed 1 & Seed 2 & Mean & Seed 0 & Seed 1 & Seed 2 & Mean \\
        \midrule
    \endhead
    \midrule
    \endfoot
    \bottomrule
    \endlastfoot
    \multicolumn{10}{l}{\textit{Baselines}}\\*
    --- & Clean-only & 72.48 & 72.09 & 72.13 & 72.23 & 29.61 & 31.63 & 34.55 & 31.93 \\
    --- & Full generation$^{\dagger}$ & 74.14 & 72.79 & 72.25 & 73.06 & 33.27 & 36.09 & 32.89 & 34.08 \\
    \midrule
    \multicolumn{10}{l}{\textit{$K=4$ generated conditions}}\\*
    1 & R,S,F,L & 72.99 & 73.22 & 73.95 & 73.39 & 32.21 & 37.68 & 34.03 & \textbf{34.64} \\
    1 & R,S,D,L$^{\dagger}$ & 74.04 & 74.87 & 74.85 & 74.59 & 32.01 & 36.34 & 35.57 & \textbf{34.64} \\
    3 & S,F,D,L & 74.60 & 73.02 & 74.00 & 73.88 & 34.51 & 33.09 & 32.86 & 33.49 \\
    4 & R,S,F,D & 72.73 & 73.33 & 73.93 & 73.33 & 32.45 & 32.07 & 34.29 & 32.94 \\
    5 & R,F,D,L & 74.20 & 73.38 & 73.49 & 73.69 & 27.45 & 37.86 & 31.05 & 32.12 \\
    \midrule
    \multicolumn{10}{l}{\textit{$K=3$ generated conditions}}\\*
    1 & R,F,D & 73.58 & 73.43 & 73.86 & 73.62 & 32.63 & 36.88 & 35.73 & \textbf{35.08} \\
    2 & S,D,L$^{\dagger}$ & 73.55 & 73.10 & 73.83 & 73.49 & 31.35 & 38.69 & 34.59 & 34.88 \\
    3 & S,F,L & 73.84 & 74.15 & 74.11 & 74.03 & 32.96 & 36.60 & 34.28 & 34.61 \\
    4 & R,F,L & 74.41 & 72.72 & 73.92 & 73.68 & 32.90 & 36.78 & 33.48 & 34.39 \\
    5 & R,D,L$^{\dagger}$ & 73.41 & 73.97 & 74.00 & 73.80 & 34.78 & 36.79 & 31.51 & 34.36 \\
    6 & S,F,D & 74.41 & 73.75 & 74.03 & 74.06 & 33.53 & 35.26 & 33.58 & 34.12 \\
    7 & R,S,L & 73.25 & 73.26 & 73.90 & 73.47 & 32.44 & 37.04 & 32.30 & 33.93 \\
    8 & R,S,D & 74.30 & 72.32 & 73.38 & 73.33 & 31.63 & 36.09 & 33.64 & 33.79 \\
    9 & F,D,L & 74.19 & 73.32 & 72.85 & 73.46 & 31.32 & 36.24 & 33.15 & 33.57 \\
    10 & R,S,F & 73.04 & 72.80 & 72.84 & 72.89 & 33.81 & 35.79 & 30.93 & 33.51 \\
    \midrule
    \multicolumn{10}{l}{\textit{$K=2$ generated conditions}}\\*
    1 & D,L$^{\dagger}$ & 73.53 & 74.07 & 72.71 & 73.44 & 32.58 & 37.13 & 34.08 & \textbf{34.60} \\
    2 & R,L$^{\dagger}$ & 73.00 & 73.65 & 74.01 & 73.55 & 34.47 & 35.87 & 32.52 & 34.29 \\
    3 & F,D & 73.45 & 74.35 & 73.45 & 73.75 & 33.60 & 36.03 & 32.18 & 33.94 \\
    4 & F,L & 73.62 & 73.01 & 73.20 & 73.28 & 31.26 & 38.30 & 31.84 & 33.80 \\
    5 & R,F & 74.82 & 73.05 & 73.62 & 73.83 & 31.81 & 35.95 & 33.13 & 33.63 \\
    6 & R,S & 73.62 & 73.76 & 73.24 & 73.54 & 30.61 & 37.28 & 31.87 & 33.25 \\
    7 & R,D & 74.16 & 74.40 & 73.75 & 74.11 & 31.22 & 36.55 & 31.79 & 33.19 \\
    8 & S,L & 74.30 & 73.92 & 72.87 & 73.70 & 28.27 & 36.75 & 33.67 & 32.90 \\
    9 & S,F & 73.32 & 73.96 & 74.03 & 73.77 & 31.59 & 35.42 & 30.03 & 32.35 \\
    10 & S,D & 73.77 & 74.42 & 73.02 & 73.74 & 29.71 & 32.79 & 33.74 & 32.08 \\
    \midrule
    \multicolumn{10}{l}{\textit{$K=1$ generated condition}}\\*
    1 & S & 72.91 & 73.89 & 74.27 & 73.69 & 31.06 & 36.05 & 35.95 & \textbf{34.36} \\
    2 & R$^{\dagger}$ & 74.52 & 73.52 & 73.44 & 73.83 & 32.76 & 37.12 & 31.79 & 33.89 \\
    3 & L & 73.64 & 73.44 & 72.17 & 73.08 & 29.42 & 38.42 & 32.78 & 33.54 \\
    4 & D & 74.63 & 73.94 & 73.25 & 73.94 & 30.12 & 35.58 & 32.48 & 32.73 \\
    5 & F & 72.06 & 73.05 & 72.57 & 72.56 & 28.08 & 34.09 & 32.94 & 31.70 \\
\end{longtable}
\endgroup

Table~\ref{tab:rtdetr_external_domains} reports domain-specific results for Clean-only, Full generation, matched Full, and the selected configurations.

\begin{table}[htbp]
    \centering
    \caption{\textbf{RT-DETRv2-S external AP by test domain.}
Values are means $\pm$ sample standard deviations.
SDL uses 13 training runs; all other rows use seeds 0, 1, and 2.
The paired 13-run comparisons against ordinary and matched Full
are reported in Table~\ref{tab:extended_full_domains}.
Matched Full retains all five conditions with generated-image
sampling probability $3/8$.}
    \label{tab:rtdetr_external_domains}
    \small
    \renewcommand{\arraystretch}{0.7}
    \begin{tabular*}{\linewidth}
        {@{\extracolsep{\fill}}clrrr@{}}
        \toprule
        $K$ & Training configuration
            & Real AP $\uparrow$
            & Synthetic AP $\uparrow$
            & External AP $\uparrow$ \\
        \midrule
        0 & Clean-only
          & $38.28 \pm 0.68$
          & $25.58 \pm 4.52$
          & $31.93 \pm 2.48$ \\
        \midrule
        5 & Full generation
          & $37.25 \pm 0.95$
          & $30.92 \pm 4.29$
          & $34.08 \pm 1.74$ \\
        5 & Matched Full ($3/8$)
          & $38.25 \pm 1.34$
          & $27.29 \pm 7.05$
          & $32.77 \pm 3.78$ \\
        4 & RSDL
          & $38.62 \pm 0.49$
          & $30.66 \pm 4.60$
          & $34.64 \pm 2.31$ \\
        3 & SDL
        & $38.94 \pm 0.95$
        & $35.00 \pm 6.17$
        & $36.97 \pm 3.27$ \\
        3 & RDL
          & $37.74 \pm 1.59$
          & $30.98 \pm 4.17$
          & $34.36 \pm 2.66$ \\
        2 & DL
          & $38.62 \pm 1.34$
          & $30.57 \pm 3.86$
          & $34.60 \pm 2.32$ \\
        2 & RL
          & $38.89 \pm 0.87$
          & $29.69 \pm 4.16$
          & $34.29 \pm 1.68$ \\
        1 & R
          & $38.51 \pm 0.60$
          & $29.27 \pm 5.09$
          & $33.89 \pm 2.84$ \\
        \bottomrule
    \end{tabular*}
\end{table}

In the original evaluation over seeds 0, 1, and 2, six of the nine
selected configurations have higher real-test mean AP than Clean-only. The real-test differences for SDL and
RSD are $+0.03$ and $-1.64$ AP points, respectively, while their
synthetic-test differences are $+5.86$ and $+3.05$ points.

\subsection{External Evaluation at Matched Sampling Ratios}
\label{app:matched_ratio}

Under uniform image sampling, a subset of $K$ conditions contributes $146K$ generated images alongside 730 clean images, giving a generated sampling proportion of $p_{\mathrm{gen}}=K/(5+K)$. To control this proportion, we retain all five conditions in Full generation and reduce its generated sampling proportion to the corresponding value for each $K$. The underlying image pool is unchanged: the sampler thins the original shuffled stream by retaining clean entries and reducing the acceptance rate of generated entries uniformly across the five conditions. We follow the external training protocol in Section~\ref{sec:experimental_setup}, using 6,000 successful optimizer updates, final EMA evaluation, and seeds 0, 1, and 2.

\begin{table}[htbp]
    \centering
    \caption{\textbf{Full generation at matched clean/generated sampling ratios.}
    $K$ denotes the size of the selected subset whose sampling ratio is
    matched; Full generation retains all five conditions in every row.
    Scores are external AP, defined as the equal-weight mean of AP on
    the pooled real test set and the synthetic test set.
    Mean averages seeds 0, 1, and 2.}
    \label{tab:full_matched_ratio}
    \small
    \begin{tabular*}{\linewidth}{@{\extracolsep{\fill}}ccrrrr@{}}
        \toprule
        Matched $K$ & $p_{\mathrm{gen}}$ & Seed 0 & Seed 1 & Seed 2 & Mean \\
        \midrule
        4 & $4/9$ (44.44\%) & 32.04 & 36.21 & 34.78 & 34.34 \\
        3 & $3/8$ (37.50\%) & 31.23 & 37.08 & 30.01 & 32.77 \\
        2 & $2/7$ (28.57\%) & 32.57 & 35.78 & 34.80 & 34.38 \\
        1 & $1/6$ (16.67\%) & 32.62 & 32.26 & 34.36 & 33.08 \\
        \bottomrule
    \end{tabular*}
\end{table}

Comparing Table~\ref{tab:full_matched_ratio} with the algorithm outputs in Table~\ref{tab:main_detection_results}, the RSDL, SDL, DL, and R outputs exceed the corresponding matched-ratio Full means by 0.30, 2.11, 0.22, and 0.81 AP points, respectively. The alternative three-condition output RDL also exceeds its matched-ratio Full baseline, whereas the two-condition output RL is slightly lower (34.29 versus 34.38).

\Needspace{32\baselineskip}
\begingroup
\subsection{Additional Training Seeds and Statistical Analysis}
\label{app:additional_seeds}

We extend the RT-DETRv2-S comparisons of SDL ($\lambda=0.6$)
against ordinary Full and matched-ratio Full, and the YOLO11m
comparison of RSD ($\lambda=0.3$) against ordinary Full,
to the same ten additional training seeds.
RT-DETRv2-S follows Section~\ref{sec:experimental_setup} with
6,000 successful optimizer updates, and YOLO11m follows
Appendix~\ref{app:yolo_setup} with 5,500 successful optimizer updates;
both use final EMA evaluation.
Table~\ref{tab:additional_seed_results} reports the additional runs.
Results for the original seeds 0, 1, and 2 appear in
Tables~\ref{tab:per_seed_aggregate_ap} and~\ref{tab:full_matched_ratio}
for RT-DETRv2-S and Table~\ref{tab:yolo_external_all_subsets} for YOLO11m.

\begin{table}[H]
    \centering
    \caption{\textbf{External AP across ten additional training seeds.}
    External AP is the equal-weight mean of real-test and synthetic-test AP.
    $p_{\mathrm{gen}}$ denotes the generated-image sampling proportion.
    Full and Matched Full retain all five conditions;
    SDL retains snow, dust, and low light, and RSD retains rain, snow, and dust.}
    \label{tab:additional_seed_results}
    \small
    \begin{tabular*}{\linewidth}
        {@{\extracolsep{\fill}}rrrrrr@{}}
        \toprule
        & \multicolumn{3}{c}{RT-DETRv2-S}
        & \multicolumn{2}{c}{YOLO11m} \\
        \cmidrule(lr){2-4}\cmidrule(lr){5-6}
        Seed & Full & Matched Full & SDL & Full & RSD \\
        $p_{\mathrm{gen}}$ & $1/2$ & $3/8$ & $3/8$ & $1/2$ & $3/8$ \\
        \midrule
        705851  & 38.90 & 37.01 & 40.61 & 29.54 & 28.54 \\
        22043   & 36.48 & 39.48 & 39.78 & 29.07 & 29.53 \\
        990134  & 37.09 & 38.70 & 38.96 & 29.74 & 28.69 \\
        6256665 & 35.62 & 35.65 & 36.59 & 27.29 & 29.79 \\
        4681127 & 29.47 & 28.23 & 30.37 & 27.80 & 29.28 \\
        6273065 & 37.88 & 37.21 & 38.04 & 27.93 & 29.64 \\
        234200  & 35.10 & 34.94 & 35.25 & 28.05 & 29.02 \\
        1552497 & 38.34 & 38.34 & 39.48 & 29.12 & 29.19 \\
        3575304 & 35.53 & 36.88 & 36.91 & 29.13 & 30.18 \\
        2449726 & 37.12 & 36.93 & 39.97 & 28.71 & 28.74 \\
        \bottomrule
    \end{tabular*}
\end{table}

For each comparison, we pair external AP by training seed and test
the mean difference against zero using a two-sided paired $t$-test
over the original three seeds and the ten additional seeds ($n=13$).
We apply Holm correction across the three comparisons.
Table~\ref{tab:paired_seed_statistics} reports the mean paired gains,
individual 95\% $t$ confidence intervals, and adjusted $p$-values.

\textbf{Domain-specific results against Full generation.}
Table~\ref{tab:extended_full_domains} separates the real and synthetic
results for the same 13 paired runs analyzed above.
SDL exceeds ordinary and matched Full by 1.15 and 0.73 real-test AP
points, respectively; the corresponding synthetic-test gains are 1.44
and 2.18 points. YOLO11m RSD exceeds Full by 0.50 real-test AP and
0.98 synthetic-test AP.

\begin{table}[!htbp]
    \centering
    \caption{\textbf{Domain-specific AP for the 13-run Full comparisons.}
    Values are means $\pm$ sample SD over seeds 0, 1, and 2 and the ten
    additional seeds in Table~\ref{tab:additional_seed_results}.
    Matched Full retains all five conditions with generated-image
    sampling probability $3/8$.}
    \label{tab:extended_full_domains}
    \small
    \begin{tabular*}{\linewidth}{@{\extracolsep{\fill}}llrr@{}}
        \toprule
        Detector & Configuration & Real AP $\uparrow$ & Synthetic AP $\uparrow$ \\
        \midrule
        RT-DETRv2-S & Full & $37.80 \pm 0.94$ & $33.56 \pm 5.33$ \\
        & Matched Full ($3/8$) & $38.21 \pm 0.79$ & $32.82 \pm 7.21$ \\
        & SDL & $38.94 \pm 0.95$ & $35.00 \pm 6.17$ \\
        \midrule
        YOLO11m & Full & $31.27 \pm 1.04$ & $25.76 \pm 1.17$ \\
        & RSD & $31.77 \pm 1.01$ & $26.75 \pm 0.87$ \\
        \bottomrule
    \end{tabular*}
\end{table}

\textbf{Additional comparisons with Clean-only.}
Table~\ref{tab:clean_only_extension_domains} reports five paired
RT-DETRv2-S runs and thirteen paired YOLO11m runs using the training
protocols in Section~\ref{sec:experimental_setup} and
Appendix~\ref{app:yolo_setup}.

\begin{table}[H]
    \centering
    \caption{\textbf{Domain-specific AP in the reported Clean-only comparisons.}
    Values are means $\pm$ sample SD over the five RT-DETRv2-S pairs
    and thirteen YOLO11m pairs specified in the text.}
    \label{tab:clean_only_extension_domains}
    \small
    \begin{tabular*}{\linewidth}{@{\extracolsep{\fill}}llrr@{}}
        \toprule
        Detector & Configuration & Real AP $\uparrow$ & Synthetic AP $\uparrow$ \\
        \midrule
        RT-DETRv2-S & Clean-only & $37.86 \pm 0.84$ & $23.73 \pm 4.25$ \\
        & SDL & $38.89 \pm 0.51$ & $31.01 \pm 4.87$ \\
        \midrule
        YOLO11m & Clean-only & $32.06 \pm 0.86$ & $23.66 \pm 0.82$ \\
        & RSD & $32.27 \pm 1.13$ & $26.73 \pm 0.70$ \\
        \bottomrule
    \end{tabular*}
\end{table}

For the runs in Table~\ref{tab:clean_only_extension_domains}, the
real-test mean gains over Clean-only are 1.04 AP for SDL and 0.22 AP
for RSD; the synthetic-test gains are 7.29 and 3.07 AP, respectively. Gains are computed from unrounded paired scores.
The real-domain improvements are smaller than the synthetic-domain improvements.
Two-stage generation preserves target geometry for annotation reuse;
further work can calibrate weather intensity, depth-dependent
attenuation, and camera noise while preserving this shared target
reference, then re-estimate detector responses for condition selection.
\endgroup

\subsection{RT-DETRv2-S Condition-Selection Paths}
\label{app:rtdetr_selection_paths}

Table~\ref{tab:condition_selection} records the deletion paths for
all distinct terminal sets. Each run starts from the five-condition set
using the full-precision RT-DETRv2-S response matrix.
Fog is removed first for every positive $\lambda$ shown.

\begin{table}[!htbp]
    \centering
    \caption{\textbf{Condition selection.} Representative $\lambda$ values for all distinct terminal sets; each run restarts from the full set using the full-precision matrix. $K$ counts retained conditions; R/S/F/D/L denote rain/snow/fog/dust/low light.}
    \label{tab:condition_selection}
    \small
    \renewcommand{\arraystretch}{0.7}
    \begin{tabular*}{\linewidth}{@{\extracolsep{\fill}}cllc@{}}
        \toprule
        $\lambda$ & Deletion order & Retained conditions & $K$ \\
        \midrule
        0 & -- & Rain, Snow, Fog, Dust, Low light & 5 \\
        0.3 & F & Rain, Snow, Dust, Low light & 4 \\
        0.6 & F $\rightarrow$ R & Snow, Dust, Low light & 3 \\
        0.8 & F $\rightarrow$ S & Rain, Dust, Low light & 3 \\
        2 & F $\rightarrow$ S $\rightarrow$ R & Dust, Low light & 2 \\
        4 & F $\rightarrow$ S $\rightarrow$ D & Rain, Low light & 2 \\
        6 & F $\rightarrow$ S $\rightarrow$ D $\rightarrow$ L & Rain & 1 \\
        \bottomrule
    \end{tabular*}
\end{table}

We evaluate $J_\lambda$ for all $31$ nonempty subsets of the five
candidate conditions using the full-precision RT-DETRv2-S response matrix.
At $\lambda=0.6$, exhaustive maximization selects RFL, whose objective
value exceeds that of greedy SDL by $0.000662$ ($0.018\%$).
Mean external AP over seeds 0, 1, and 2 is $34.88$ for SDL and $34.39$ for RFL.
The coverage--redundancy objective and downstream AP therefore rank
these two subsets differently.

\clearpage
\section{Response Similarity and Cross-Condition Transfer}
\label{app:response_transfer}

\begin{figure}[htbp]
    \centering
    \includegraphics[width=0.60\linewidth]{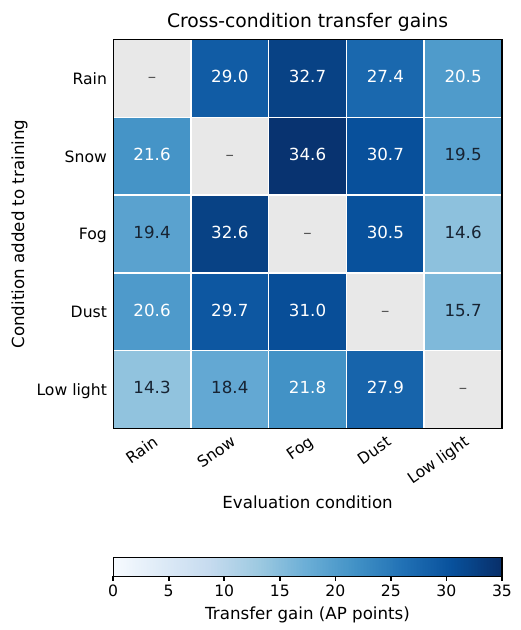}
    \caption{\textbf{Cross-condition transfer gains.}
    Gains average training seeds 1, 2, and 3.
    Rows identify the condition added to clean training data, and columns
    identify the evaluation condition. Entries are AP-point improvements
    over a duplicated-clean control; self-condition entries are omitted.}
    \label{fig:response_transfer}
\end{figure}

We relate the context-response matrix used for condition selection (Figure~\ref{fig:response_similarity}) to single-condition transfer measurements.
The response matrix comes from the detector trained on 409 clean images with seed 0 and frozen after 6,000 successful updates; the transfer models follow the separate protocol below.
Figure~\ref{fig:response_transfer} reports directed gains; the corresponding
symmetric-gain scatter appears in Figure~\ref{fig:response_transfer_scatter}.

\textbf{Auxiliary training protocol.}
For each seed $s\in\{1,2,3\}$, five RT-DETRv2-S models are trained on 102 clean sources and their 102 generated variants under one condition; a sixth model uses two copies of the clean sources as a matched 204-record control.
All models start independently from the same official COCO-pretrained weights.
Each fit runs for 400 attempted updates with batch size 17 (6,800 image presentations), using AdamW with learning rate and weight decay $10^{-4}$, 50 warmup attempts, and a tenfold learning-rate reduction after attempt 300.
Inputs are resized to $960\times960$.
Among EMA checkpoints at attempts $50,100,\ldots,400$, the earliest maximum AP on 22 clean-validation images selects the checkpoint.
Each selected model is evaluated on the five generated-condition versions of those 22 validation sources, yielding 90 AP measurements in total.

\textbf{Transfer measures.}
Let $f_a^{(s)}$ be the model trained with condition $a$, and $f_{\mathrm{ctrl}}^{(s)}$ its same-seed duplicated-clean control.
For $a\ne b$, the directed transfer gain is
\begin{equation}
    g_{a\to b}^{(s)}
    =\operatorname{AP}_{b}\!\left(f_a^{(s)}\right)
    -\operatorname{AP}_{b}\!\left(f_{\mathrm{ctrl}}^{(s)}\right),
    \label{eq:cross_condition_transfer}
\end{equation}
where AP uses the 0--100 scale, so gains are absolute AP points.
For each unordered pair, we average the two directions and then the three seeds:
\begin{equation}
    G_{ab}^{(s)}=\frac{g_{a\to b}^{(s)}+g_{b\to a}^{(s)}}{2},
    \qquad
    \overline{G}_{ab}=\frac{1}{3}\sum_{s=1}^{3}G_{ab}^{(s)}.
    \label{eq:symmetric_condition_transfer}
\end{equation}
The primary correlations compare $S_{ab}$ with $\overline{G}_{ab}$ over the ten unordered pairs, excluding the diagonal.
We compute correlations after averaging gain values.
Pearson $r$ is calculated from the raw similarity and gain values; Spearman $\rho$ uses their average ranks.
The directed analysis retains all 20 off-diagonal directions, associating the same symmetric similarity $S_{ab}=S_{ba}$ with each direction separately.

\textbf{Detailed results.}
Table~\ref{tab:transfer_pairs} reports the symmetric gains for each training seed and their mean.
For context responses, the mean-gain correlations are $\rho=0.879$ and $r=0.908$ for symmetric transfer, and $\rho=0.737$ and $r=0.753$ for directed transfer (Table~\ref{tab:transfer_correlations}).
The symmetric per-seed Spearman correlations range from 0.733 to 0.830.
The table also compares object-pooled responses, using the same frozen detector and
paired-difference calculation. Object pooling uses the saved
binary source-UAV segmentation masks (SAM core masks), from
which the protection masks are derived by dilation. These
binary masks are mapped directly from the source-image grid
to the feature grid by area averaging.
For RT-DETRv2-S context pooling, the binary protection masks
are resized to the $960\times960$ detector-input grid using
nearest-neighbor interpolation and further dilated with a
$9\times9$ square kernel, corresponding to a radius of four
pixels. The pooling window is centered on the source bounding
box. Its side length is four times the longer box side on this
grid, with a minimum of 64 pixels, and the window is clipped
at image boundaries. The remaining region is mapped to the
feature grid by area averaging.

\begin{table}[t]
\centering
\caption{\textbf{Symmetric cross-condition transfer gains.}
$S_{ab}$ is the context-response similarity used for selection.
Gains are AP points, and Mean averages seeds 1, 2, and 3.
All calculations use full-precision inputs.}
\label{tab:transfer_pairs}
\small
\begin{tabular*}{\linewidth}
{@{\extracolsep{\fill}}lrrrrr@{}}
\toprule
Pair & $S_{ab}$ & Seed 1 & Seed 2 & Seed 3 & Mean \\
\midrule
R--S & 0.500 & 27.29 & 23.80 & 24.75 & 25.28 \\
R--F & 0.379 & 27.55 & 25.33 & 25.21 & 26.03 \\
R--D & 0.314 & 29.14 & 19.82 & 23.03 & 23.99 \\
R--L & 0.146 & 20.41 & 14.84 & 16.87 & 17.37 \\
S--F & 0.618 & 32.79 & 33.73 & 34.19 & 33.57 \\
S--D & 0.460 & 30.63 & 31.65 & 28.34 & 30.21 \\
S--L & 0.176 & 20.00 & 19.57 & 17.16 & 18.91 \\
F--D & 0.499 & 32.83 & 31.32 & 28.14 & 30.76 \\
F--L & 0.278 & 17.82 & 20.73 & 16.04 & 18.20 \\
D--L & 0.170 & 22.81 & 23.19 & 19.47 & 21.82 \\
\bottomrule
\end{tabular*}
\end{table}

\begin{table}[H]
    \centering
    \caption{\textbf{Response--transfer correlations.}
    Mean-gain rows correlate similarities with gains averaged over seeds; seed rows use that seed's gains with the same fixed response matrix.
    $n$ counts the condition pairs or directed entries used in each correlation.}
    \label{tab:transfer_correlations}
    \small
    \begin{tabular*}{\linewidth}{@{\extracolsep{\fill}}lll lrr@{}}
        \toprule
        Response & Transfer & $n$ & Gain values & Spearman $\rho$ & Pearson $r$ \\
        \midrule
        Context & Symmetric & 10 & Mean gains & 0.879 & 0.908 \\
        Context & Symmetric & 10 & Seed 1 & 0.733 & 0.843 \\
        Context & Symmetric & 10 & Seed 2 & 0.830 & 0.853 \\
        Context & Symmetric & 10 & Seed 3 & 0.830 & 0.921 \\
        \midrule
        Context & Directed & 20 & Mean gains & 0.737 & 0.753 \\
        Context & Directed & 20 & Seed 1 & 0.625 & 0.690 \\
        Context & Directed & 20 & Seed 2 & 0.580 & 0.615 \\
        Context & Directed & 20 & Seed 3 & 0.764 & 0.821 \\
        \midrule
        Object & Symmetric & 10 & Mean gains & 0.855 & 0.903 \\
        Object & Directed & 20 & Mean gains & 0.694 & 0.748 \\
        \bottomrule
    \end{tabular*}
\end{table}

\clearpage
\begingroup
\section{Same-Size Condition-Selection Baselines}
\label{app:selection_baselines}

\subsection{Comparison Protocol and Validation Selection}

We compare each reported algorithm output with baselines selecting the same number of conditions $K$. For a given detector and $K$, the external training pool contains 730 clean images and $146K$ generated images. Uniform image sampling gives a generated-image proportion of $K/(5+K)$. The training recipe, update budget, final-EMA evaluation, and seeds 0, 1, and 2 are shared across subsets within each detector. We reuse the corresponding subset-training results to evaluate the selection rules. External AP is computed as the equal-weight mean of AP on the pooled real test set and AP on the synthetic test set within each seed, then averaged across the three seeds.

Uniform random selection assigns probability $1/\binom{5}{K}$ to every size-$K$ subset. We compute its expected external AP exactly over all 5, 10, 10, and 5 subsets for $K=1,2,3,4$, respectively.

Validation-based selection uses models trained under the internal protocol in Section~\ref{sec:experimental_setup}, with 511 clean images and $102K$ generated images. Each subset is scored using its final-EMA AP on the held-out internal validation partition. We average AP equally over the six domains (clean and the five generated conditions), then over seeds 0, 1, and 2, and select the highest-scoring subset among all size-$K$ candidates. The external-protocol models evaluate the selected subset on the external test sets. Table~\ref{tab:baseline_subsets} lists the selected conditions. At $K=1$, validation selection and our RT-DETRv2-S output both select Rain, which achieves 33.89 external AP compared with the random expectation of 33.24.

\subsection{Selection from Response Similarities}

K-means, HC, and FF use the full-precision detector-specific response matrix $S$ computed from the 102 training sources. Set $d_{ij}=1-S_{ij}$.

K-means uses the Euclidean geometry induced by the Gram matrix $S=XX^\top$, where the row vectors satisfy $\|x_i-x_j\|^2=2(1-S_{ij})$. We enumerate all partitions into $K$ nonempty clusters and minimize the within-cluster sum of squared distances to the centroids. Each cluster contributes the condition nearest its centroid. There are 15, 25, and 10 partitions for $K=2,3,4$, respectively. Optimal partitions are weighted uniformly; within each partition, tied nearest-centroid representatives are also weighted uniformly.

HC uses average-linkage clustering with distance $d_{ij}$ and stops at $K$ clusters. Each cluster contributes a medoid minimizing the sum of distances to its other members, with equal weight assigned to tied medoids. FF starts from the global medoid, which minimizes the sum of distances to all conditions. It then repeatedly adds the condition maximizing its minimum distance to the retained set, with uniform tie handling. The two matrices have unique global medoids and no linkage or farthest-first ties. K-means and HC yield identical distributions over selected subsets for all reported detector--$K$ pairs, so their external AP is combined in Table~\ref{tab:selection_baselines}.

\begin{table}[!htbp]
    \centering
    \caption{\textbf{Conditions selected by the baselines.}
    Slashes separate tied alternatives with equal probability. Condition abbreviations follow Table~\ref{tab:condition_selection}.}
    \label{tab:baseline_subsets}
    \small
    \renewcommand{\arraystretch}{0.7}
    \begin{tabular*}{\linewidth}{@{\extracolsep{\fill}}clll@{}}
        \toprule
        $K$ & Validation & K-means/HC & FF \\
        \midrule
        \multicolumn{4}{l}{\textit{RT-DETRv2-S}} \\
        4 & RSDL & RSDL / RFDL & RFDL \\
        3 & RSL & RFL & RFL \\
        2 & RD & SL & FL \\
        \midrule
        \multicolumn{4}{l}{\textit{YOLO11m}} \\
        4 & RSDL & RSFD / RSFL & RSFL \\
        3 & RSD & RSD & RSL \\
        2 & FD & RL & RL \\
        \bottomrule
    \end{tabular*}
\end{table}

\Needspace{8\baselineskip}
\subsection{Coverage and Redundancy at \texorpdfstring{$K=4$}{K=4}}

At $K=4$, both clustering methods group Snow with Fog for RT-DETRv2-S and Dust with Low light for YOLO11m; the other three conditions form singleton clusters. Either member of the paired cluster is an equally valid representative. Table~\ref{tab:baseline_k4} shows that the resulting alternatives have equal coverage $F(\mathcal A)$ but different redundancy $R(\mathcal A)$, as defined in Equation~(\ref{eq:coverage_redundancy}). Our backward greedy algorithm independently selects RSDL for RT-DETRv2-S and RSFD for YOLO11m, the lower-redundancy alternatives. Redundancy accounts for the representative's similarities to the other retained conditions, which differ between the two choices. Relative to uniform averaging over these alternatives, the selected sets improve external AP by 1.26 and 0.31 points, respectively.

\begin{table}[!htbp]
    \centering
    \caption{\textbf{Equal coverage and different redundancy at $K=4$.}
    Values use the full-precision response matrices. Bold marks the highest external AP for each detector.}
    \label{tab:baseline_k4}
    \small
    \renewcommand{\arraystretch}{0.7}
    \begin{tabular*}{\linewidth}{@{\extracolsep{\fill}}llrrr@{}}
        \toprule
        Detector & Conditions & $F(\mathcal A)$ & $R(\mathcal A)$ & External AP $\uparrow$ \\
        \midrule
        RT-DETRv2-S & RSDL (ours) & 4.6183 & 1.7664 & \textbf{34.64} \\
                    & RFDL & 4.6183 & 1.7863 & 32.12 \\
        \midrule
        YOLO11m & RSFD (ours) & 4.8227 & 1.4486 & \textbf{29.18} \\
                & RSFL & 4.8227 & 1.6332 & 28.56 \\
        \bottomrule
    \end{tabular*}
\end{table}

\endgroup
\clearpage
\begingroup
\section{Failure Modes in Single-Stage Generation}
\label{app:single_stage_examples}

We examine whether direct weather editing preserves the source annotations for detector training.
Figure~\ref{fig:single_stage_examples} presents nine single-stage trial outputs under dust, snow, rain, and fog.

\begin{figure}[H]
    \centering
    \includegraphics[width=0.88\linewidth]{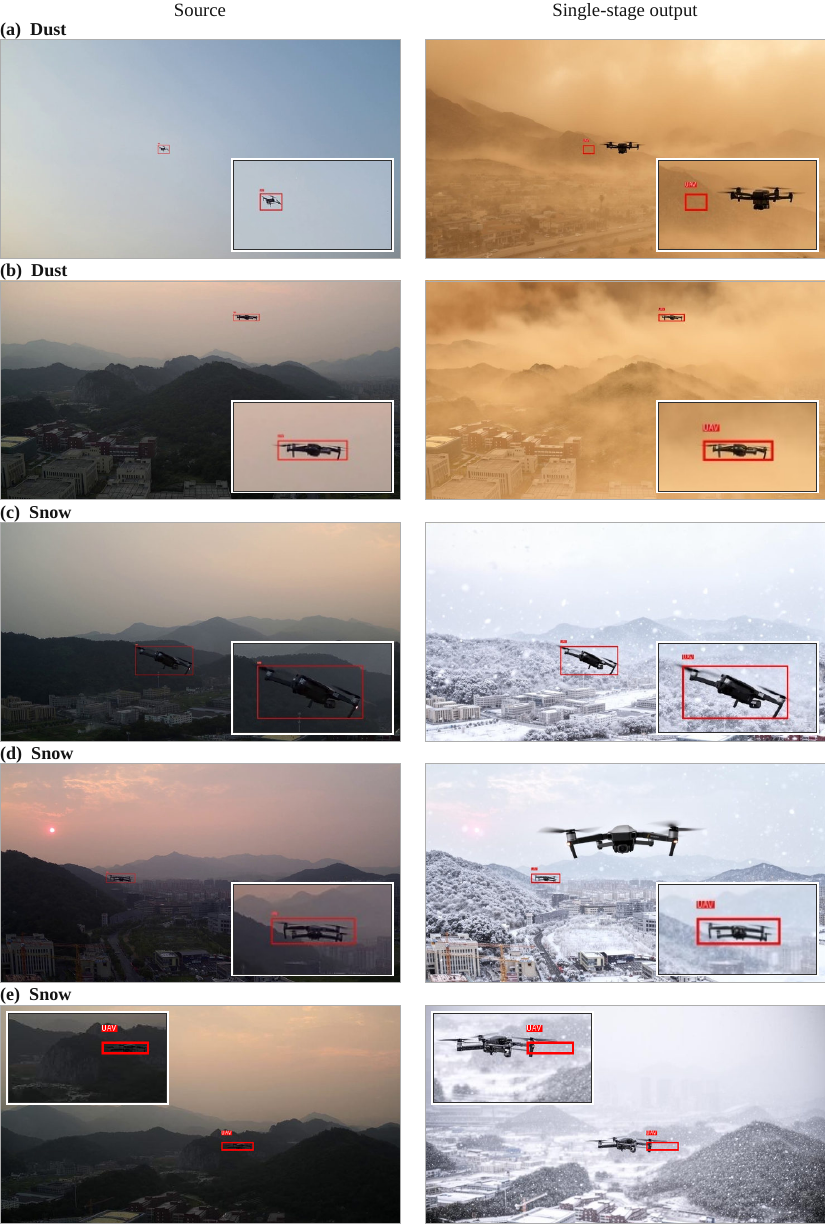}
    \caption{\textbf{Single-stage generation trials.}
    (a)--(e) Dust and snow examples.
    Each row shows the source image (left) and a single-stage output (right).
    Red boxes reproduce the source annotations.
    Insets use matched crop windows and display scales within each pair.}
    \label{fig:single_stage_examples}
\end{figure}

\clearpage

Panels~(a) and~(e) show target enlargement and displacement, while~(d) introduces an additional UAV absent from the annotations.
In~(h) and~(i), the generated UAV extends beyond the source box.
These failures motivate separating environmental editing from source-UAV integration to support annotation reuse.

\begin{figure}[H]
    \centering
    \includegraphics[width=0.88\linewidth]{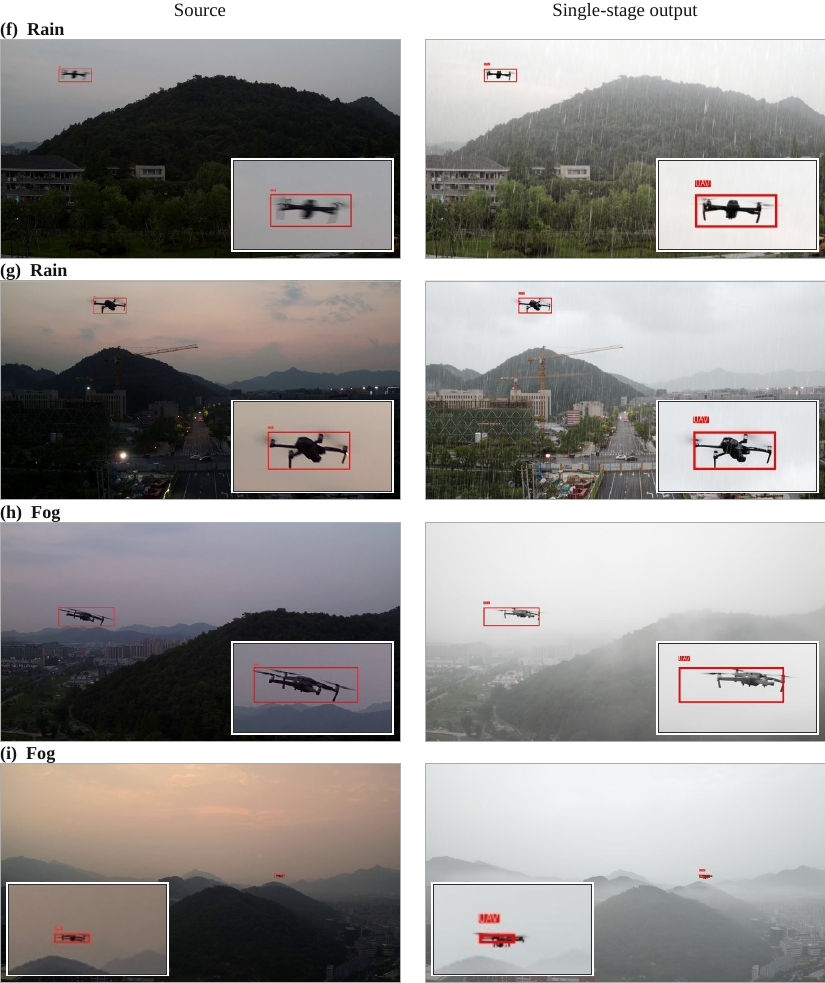}
    \addtocounter{figure}{-1}
    \caption{\textbf{Single-stage generation trials (continued).}
    (f)--(i) Rain and fog examples, with the same annotation and crop conventions.}
    \label{fig:single_stage_examples_continued}
\end{figure}

\endgroup
\clearpage
\section{Two-Stage Generation with a Second Generator}
\label{app:generator_transfer}
\begingroup
\setlength{\intextsep}{6pt}
\setlength{\textfloatsep}{6pt}

We apply the pipeline in Section~\ref{sec:decoupled_generation}
with pretrained FLUX.2-klein-base-9B \citep{bfl2026flux2klein},
without fine-tuning or adapters.
We generate rain, snow, fog, and dust variants for the 22
generation sources in the internal validation partition,
yielding 88 source--condition pairs.
Figure~\ref{fig:generator-transfer} shows one selected source.

For the illustrated comparison, both generators use 28 steps,
guidance 3.0, and seed 43.
The dev and klein background outputs are $1024\times576$
and $512\times288$, respectively; klein inference uses BF16.
On the $1024\times576$ preparation grid, we threshold the
stored 8-bit protection masks at $>127$ without further dilation.
Pillow GaussianBlur radii are 28 pixels for masks and
60 pixels for source images.
Both outputs are blended with the same source image and
soft mask at $512\times288$, using Lanczos resampling for
images and nearest-neighbor resampling for masks.

\begin{figure}[!htbp]
    \centering
    \begingroup
    \setlength{\parskip}{0pt}
    \newlength{\GTgap}
    \newlength{\GTcolumn}
    \setlength{\GTgap}{0.011320755\linewidth}
    \setlength{\GTcolumn}{\dimexpr(\linewidth-3\GTgap)/4\relax}
    \newcommand{\GTweather}{%
        \hbox{%
        \makebox[\GTcolumn]{\small Rain}\hspace{\GTgap}%
        \makebox[\GTcolumn]{\small Snow}\hspace{\GTgap}%
        \makebox[\GTcolumn]{\small Fog}\hspace{\GTgap}%
        \makebox[\GTcolumn]{\small Dust}}\par\vspace{2pt}}
    \includegraphics[width=\GTcolumn]{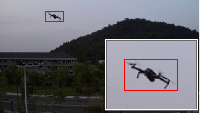}
    \par\smallskip
    {\small (a) Source reference\par}
    \smallskip
    \GTweather
    \includegraphics[width=\linewidth]{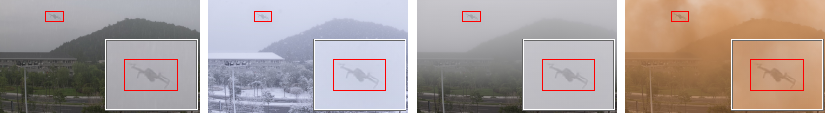}
    \par\smallskip
    {\small (b) FLUX.2-dev\par}
    \smallskip
    \GTweather
    \includegraphics[width=\linewidth]{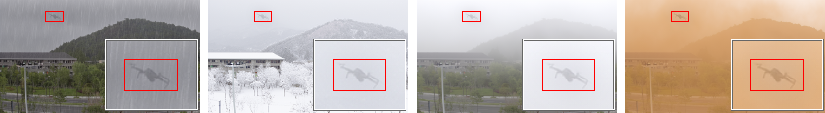}
    \par\smallskip
    {\small (c) FLUX.2-klein-base-9B\par}
    \endgroup
    \caption{\textbf{Two-stage generation with two image editors.}
    (a) Clean source reference. (b,c) Final outputs after background editing
    and source-UAV soft-mask blending under four weather conditions.
    Red boxes show the source ground-truth annotation mapped to the shared
    display grid. Lower-right insets show the same source-defined target
    region at the same magnification.}
    \label{fig:generator-transfer}
\end{figure}
\endgroup

\end{document}